\documentclass[11pt,letterpaper]{article}

\usepackage[margin=1in]{geometry}
\usepackage[utf8]{inputenc}
\usepackage[T1]{fontenc}
\usepackage{microtype}
\usepackage{amsmath,amssymb}
\usepackage{booktabs}
\usepackage[skip=4pt]{caption}
\usepackage{graphicx}
\usepackage[numbers,sort&compress]{natbib}
\usepackage{xcolor}
\usepackage{xurl}
\usepackage{hyperref}

\let\origunderscore\_
\renewcommand{\_}{\origunderscore\penalty0\hspace{0pt}}
\hypersetup{
  colorlinks=true,
  linkcolor=blue!60!black,
  citecolor=blue!60!black,
  urlcolor=blue!60!black,
  pdftitle={Who Gets to Interrupt? A Measured-Latency Diagnostic Study of Simulated Audio-Visual Manipulation}
}

\title{\textbf{Who Gets to Interrupt? A Measured-Latency Diagnostic Study of Simulated Audio-Visual Manipulation}}

\author{
  Shengzhe Fan\\
  Independent Researcher\\
  \texttt{fanshengzhe1997@gmail.com}\\
  \small \url{https://github.com/fanshengzhe97/midmotion}
}
\date{December 2026}

\begin{document}
\maketitle

\begin{abstract}
When a robot arm is already moving and a nearby person speaks or claps, inference latency consumes physical execution time while the arm keeps moving under its prior command.
Under this deadline pressure, end-to-end native audio-visual policies and modular speech-separation cascades do not produce a clean architectural winner; they fail in opposite regimes.
We introduce \textbf{MidMotion}, a simulated $50\,\text{Hz}$ ManiSkill3 diagnostic harness and technical report that charges measured synchronous GPU latency directly to command availability.
On a one-shot blind suite of $108$ paired episodes across four held-out synthetic voices, a pretrained-specialist modular separation-with-fallback cascade (MOD-SEP-FB, zero task-specific audio fine-tuning with train-split calibration) reaches $92/108$ ($85.19\%$) strict success versus $76/108$ ($70.37\%$) for a frozen native policy trained on non-overlapping audio with cross-gender bystander distractors (GRPO-V4), a confirmatory gain of $+14.81\,\text{pp}$ ($95\%$ paired $t$-CI $[+5.12, +24.51]\,\text{pp}$, Holm $p=0.0092$).
Yet closer diagnostics sharply bound both paradigms: against an unseparated modular cascade (MOD-CAS, $88/108$), separation-with-fallback adds a non-significant $+3.70\,\text{pp}$ ($p=0.3482$), and native policies still lead on single-speaker episodes ($51\text{--}53/54$ vs.\ $48/54$).
Offline counterfactual anchor-swap probes under small-scale fine-tuning stall at $19.4\text{--}33.3\%$ exact pair accuracy despite $79.2\text{--}87.5\%$ clean controls (registered \texttt{INTERMEDIATE}).
On zero-retuning recorded human audio (Suite~3A, carrying a GPU-1 canary-halt deviation), modular separation leads hybrid cocktail switches ($14/18$ vs.\ $5/18$) and avoids cough false pauses ($0/3$ vs.\ $2/3$), whereas on composed real hand claps the shared modular heuristic detector fires on $0/9$ episodes while native policies pause early in a retrospective timing diagnostic and succeed on $8/9\text{--}9/9$---an advantage left ambiguous against generic impulsive braking by the cough false pauses.
All closed-loop trials are simulated using single-seed frozen checkpoints, with four held-out synthetic speakers across Suites~1--2 and hybrid operator speech in Suite~3A.
\end{abstract}

% ============================================================================
\section{Introduction}
\label{sec:intro}

Mid-motion human interventions turn inference delay into physical motion error: every hundred milliseconds spent encoding audio, verifying who spoke, or planning a revised grasp lets the arm keep traveling along its previous trajectory.
Benchmarks for vision-language-action (VLA) and robot-use agents show that inference latency and temporal action deadlines cause steep failure cliffs even under fixed text instructions \citep{ruabench2026,vlalagbench2026,await2026}.
Adding live audio sharpens the problem into three coupled diagnostic questions:
\begin{enumerate}
  \item \textbf{Should the robot interrupt?} A responsive controller must brake quickly on urgent overrides or non-speech stop signals without pausing falsely on benign confirmations, taps, or ambient coughs.
  \item \textbf{Whose instruction should it follow?} In a multi-speaker workspace, the robot must bind commands to an enrolled operator rather than being hijacked by a same-gender or overlapping bystander.
  \item \textbf{Can it complete the intended action in time?} Even after a timely pause and correct speaker recovery, the arm must still re-grasp and hold the new target before the episode deadline.
\end{enumerate}

Two families of systems approach this problem differently.
End-to-end native audio-visual policies ingest raw audio and camera frames in one autoregressive generation call, avoiding multi-stage cascade overhead and preserving non-speech acoustic cues.
Modular speech-separation cascades combine heuristic frontends (energy VAD and a $2$-threshold transient detector) with pretrained speech specialists (speaker verification, source separation, speech recognition, and frozen text-intent parsing) before sending discrete target updates to a frozen visual controller.
Comparing only headline aggregate success rates obscures where each family actually succeeds or breaks down.

\begin{figure}[tp]
  \centering
  \includegraphics[width=\textwidth]{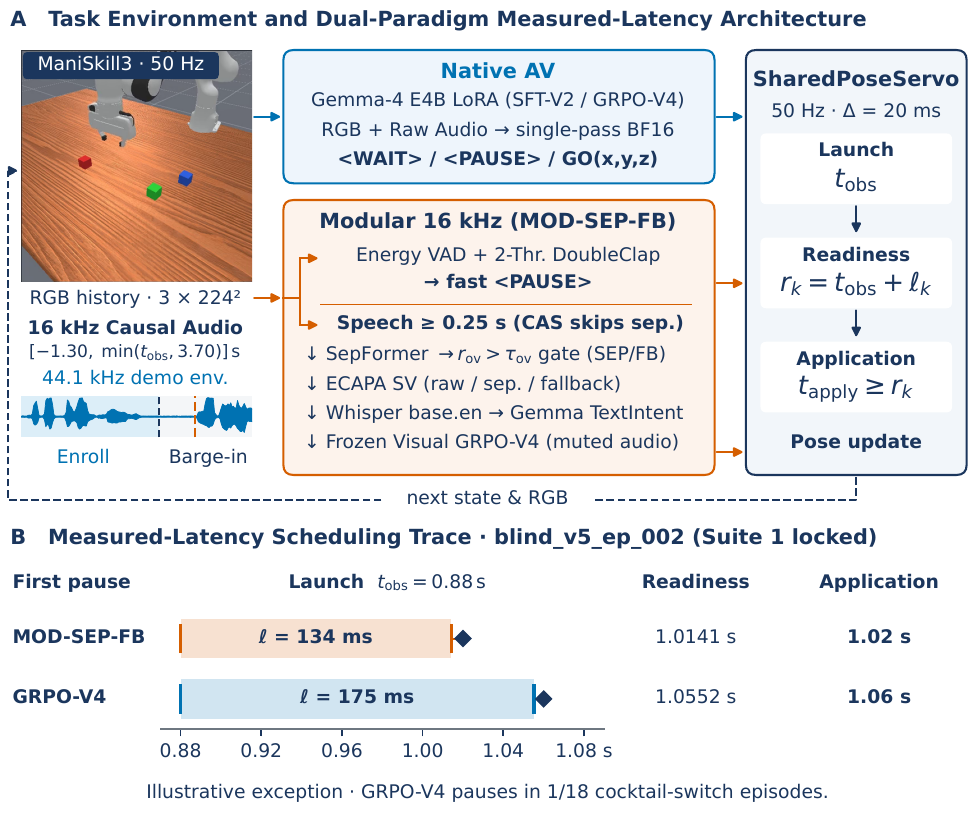}
  \caption{\textbf{MidMotion environment, dual-paradigm architecture, and measured-latency timing.} \textbf{A:} ManiSkill3 Franka Panda scene from the $50\,\text{Hz}$ post-evaluation demo of \texttt{blind\_v5\_ep\_002} ($t=0.48\,\text{s}$) with an illustrative $44.1\,\text{kHz}$ demo audio envelope; policies ingest causal $16\,\text{kHz}$ audio capped at $3.70\,\text{s}$ and route either single-pass native policies or the modular cascade (\texttt{MOD-SEP-FB} shown; variants in Section~\ref{sec:systems}) into the shared $50\,\text{Hz}$ pose servo. \textbf{B:} Locked Suite~1 trace of the first applied pause in \texttt{blind\_v5\_ep\_002} (a retrospective exception: only $1/18$ GRPO-V4 cocktail-switch episodes applies a pause), distinguishing launch ($t_{\text{obs}}=0.88\,\text{s}$), measured latency ($\ell_k=134\,\text{ms}$ vs.\ $175\,\text{ms}$), readiness ($r_k$), and next-$20\,\text{ms}$ application ($t_{\text{apply}}$).}
  \label{fig:arch}
\end{figure}

We present \textbf{MidMotion}, a non-oracle $50\,\text{Hz}$ tabletop manipulation diagnostic harness in ManiSkill3 \citep{tao2024maniskill3} (Figure~\ref{fig:arch}) that charges measured synchronous GPU inference latency directly to simulated command availability and pairs closed-loop manipulation with offline counterfactual speaker-binding probes and recorded-audio controls.
Our study freezes all checkpoints, thresholds, and evaluation splits prior to a single one-shot unsealing, and makes three concrete contributions:
\begin{itemize}
  \item \textbf{A measured-latency audio-visual manipulation diagnostic harness.} MidMotion couples a shared $50\,\text{Hz}$ pose servo to synchronously measured GPU latency, causal RGB and event-gated $16\,\text{kHz}$ audio observations, and balanced single- and multi-speaker intervention regimes without oracle transcripts.
  \item \textbf{A paired decomposition of closed-loop advantage and its boundaries.} On $108$ blind episodes, pretrained-specialist MOD-SEP-FB beats frozen non-overlapping-trained GRPO-V4 by $+14.81\,\text{pp}$ (Holm $p=0.0092$), but retrospective paired analysis reveals that unseparated MOD-CAS already captures $13$ of the $23$ wins, adding separation and fallback yields a non-significant $+3.70\,\text{pp}$ whole-system lift ($p=0.3482$), and native policies outperform modular cascades on single-speaker subtypes.
  \item \textbf{Counterfactual and recorded-audio failure diagnostics.} Offline bit-exact post-onset counterfactual twin probes show how $228/360$ ($63.3\%$) item accuracy can coexist with identical predictions across $106/180$ ($58.9\%$) swapped-anchor pairs under small-scale adaptation ($60/180$ exact pairs). On zero-retuning recorded audio (LibriSpeech \citep{panayotov2015librispeech} and ESC-50 \citep{piczak2015esc50}), modular separation leads hybrid cocktail switches ($14/18$ vs.\ $5/18$) and avoids cough false pauses ($0/3$ vs.\ $2/3$; $0/9$ vs.\ $2/9$ across negative controls), whereas native policies pause early ($9/9$ pre-speech pauses in a retrospective timing diagnostic, left ambiguous against generic impulsive braking by the $2/3$ cough false pauses) on composed real double claps where the shared heuristic detector fires on $0/9$ episodes per arm.
\end{itemize}

% ============================================================================
\section{Related Work}
\label{sec:related}

\paragraph{Delayed Manipulation and Streaming Execution.}
Recent robotics benchmarks show that uncompensated inference delay and deadline coupling degrade closed-loop manipulation, spanning charged real-time execution \citep{ruabench2026}, injected or measured inference lag \citep{vlalagbench2026}, and temporal action windows \citep{await2026}.
Asynchronous wrappers and chunking methods---including StreamRUA \citep{streamrua2026}, FlashRUA \citep{flashrua2026}, RTC \citep{rtc2025}, Training-Time RTC \citep{ttrtc2025}, VLASH \citep{vlash2025}, and AsyncVLA \citep{asyncvla2025}---mitigate motor latency in text- or state-conditioned setups without raw-audio barge-in.
Among spoken-intervention harnesses, ELLSA \citep{ellsa2025} studies listen-look-speak-act interruption while ELLSA-Bench \citep{ellsabench2026} evaluates $1\,\text{Hz}$ meta-action skills with simulation barriers on a single-user track.
DUPLA / LIBERO-OmniDuplex \citep{dupla2026} provides $10{,}000$ spoken demonstrations recorded at $10\,\text{Hz}$, including $2{,}562$ counterfactual pairs sharing pre-branch history and $680$ evaluation cases, though its released evaluation profile freezes simulation during inference.
Talk2Switch \citep{talk2switch2026} evaluates single-user intent revision under physical constraints ($88.33\%$ on Audio-Switch), and ForceDuplex \citep{forceduplex2026} achieves $125\,\text{Hz}$ local force-aware action revocation ($96/96$ stops under $500\,\text{ms}$ and a $4\,\text{ms}$ median edit-to-zero-command revocation, without reported multi-speaker authorization).
MidMotion operates at a lower $50\,\text{Hz}$ tabletop pose rate than ForceDuplex and does not emulate concurrent hardware threads, but relative to the surveyed profiles in Appendix~\ref{app:matrix} it combines non-frozen measured latency with overlapping multi-speaker authorization, offline enrollment-swap twins, and non-speech impulse controls.

\paragraph{Overlapping-Speaker Intervention and Sound-Conditioned Control.}
Speech-conditioned policies such as VLAS \citep{vlas2025} and Speech-$\pi_{0.5}$ \citep{speechpi05_2026} consume pre-execution speech instructions, while RoboOmni \citep{roboomni2025} explores proactive omni-modal manipulation with overlapping speech and acoustic events without measured-latency mid-trajectory speaker-override or double-clap braking diagnostics.
HEAR \citep{hear2026} integrates causal raw audio, mid-motion random verbal resets, and real-recording shifts into flow-matching manipulation, but defaults simulation inference latency to zero and does not separate overlapping speakers.
ListenVLA \citep{listenvla2026} constructs fixed-state audio-replacement counterfactuals measuring action-magnitude sensitivity rather than speaker-authorization polarity.
SocialVLA \citep{socialvla2026} adds a social perception gateway for failure recovery, Active Listening \citep{activelistening2026} optimizes microphone-array poses for target speech extraction without object grasping, and EMIP \citep{emip2026} studies multi-party interaction in discrete Minecraft environments.
Most closely related in real-audio diagnostics, PhysiOmniDuplex-Bench \citep{physiomniduplex2026} evaluates embodied duplex agents offline on $130$ speaker-aware real recordings and finds that offline speech enhancement (Falcon/GTCRN) degrades speaker attribution across all five tested systems while lowering character error rate on three (e.g., Gemini Live CER $82.1\% \to 70.0\%$, speaker attribution $71.4\% \to 67.2\%$); MidMotion complements this finding with closed-loop measured-latency manipulation outcomes and an offline operator-absent speaker-verification false-accept audit at a locked threshold.

\paragraph{Enrollment-Conditioned Recognition and Prospective Audio Frontends.}
Offline selective-hearing benchmarks show that baseline omni-modal models struggle with overlapping speakers: MUSI \citep{musi2026} contrasts direct streams with separation under multilingual distractors; HEAR Who Said What / A2R \citep{a2r2026} introduces a counterfactual voice-swapping dual-correctness test where baseline Gemma-4-E4B scores $2.2\text{--}5.4\%$ while $60\text{K}$-example GRPO LoRA lifts Qwen3-Omni to $70.8\%$; and TS-Encoder \citep{tsencoder2026} introduces a fixed-mixture enrollment-swap test (TA-SQA-Control, $3{,}000$ pairs) reaching $50.23\%$ exact match on MiniCPM-o~4.5 ($336.6\text{M}$ updated parameters) versus $38.27\%$ for a WeSep-BSRNN cascade.
Dedicated target-speaker ASR models---Xiaomi-CocktailASR-1 \citep{cocktailasr2026}, FAME \citep{fame2026} ($315.5\text{M}$ updated WavLM parameters, $2.05\%$ Libri2Mix WER), and Thinking in Cocktail Party \citep{thinkingcocktail2025}---likewise confirm that strong native speaker extraction is feasible with speech-scale training on distinct offline tasks.
Our counterfactual probe therefore diagnoses small-scale robotics fine-tuning ($900$ pairs, $450$ steps) rather than architectural impossibility.
Likewise, our modular failure findings apply specifically to V1's blind SepFormer-WHAMR16k separator \citep{subakan2021sepformer,maciejewski2020whamr} and heuristic SciPy clap detector, not to conditioned streaming target-speaker extraction \citep{latte2026,listenthenresynth2026,falcon2026,afwtse2026,avste2026}, false-alarm-aware absent-target suppression \citep{listenonlytome2022,avpvqe2026,tsvap2026}, self-supervised audio encoders \citep{wavjepa2025}, or streaming soundscape controllers \citep{aurchestra2026}.
Appendix~\ref{app:matrix} provides a compact positioning matrix together with primary-source section, table, and configuration locators.

% ============================================================================
\section{Diagnostic Harness and Evaluated Systems}
\label{sec:benchmark}

\subsection{Measured-Latency Control Loop and Metric Definitions}
\label{sec:formal}

MidMotion runs a Franka Panda arm in ManiSkill3 \citep{tao2024maniskill3} manipulating three colored cubes (\texttt{red}, \texttt{green}, \texttt{blue}) under a shared $50\,\text{Hz}$ operational-space pose servo ($\Delta = 0.020\,\text{s}$, $t_k = k\Delta$).
While the servo advances physics every $20\,\text{ms}$, policy inference is \emph{event-gated}, producing $3{,}026$ visual-only and $7{,}264$ audio-visual calls across Suite~1 blind; once actions differ across arms, poll times and subsequent state histories can diverge.
At each permitted policy poll $k$, the controller observes a strictly causal $3$-frame $224\times 224$ RGB history, robot proprioception, and the initial text instruction, with zero oracle transcripts for mid-motion speech.
When audio access is gated on, it additionally receives a $5\,\text{s}$ causal $16\,\text{kHz}$ mono buffer anchored at $-1.30\,\text{s}$.
This buffer holds the variable-duration pre-episode operator enrollment clip ending at $-0.15\,\text{s}$ (extracted over $[-1.30, -0.05)\,\text{s}$ by modular arms) followed by post-zero audio capped at $\min(t_{\text{obs}}, 3.70\,\text{s})$ with zero-padding thereafter; on overlapping episodes, privileged MOD-SEP-ORC substitutes the pre-mix post-zero operator waveform.

To model real inference delay deterministically without literal hardware multi-threading, the loop executes policy inference synchronously, measures wall-clock synchronous processing latency $\ell_k \ge 0$ via CUDA synchronization, and charges that interval directly to simulated command readiness:
\begin{equation}
  r_k = t_k + \max(0, \ell_k), \qquad
  j_k = \min\{j > k : j\Delta \ge r_k - 10^{-9}\}.
  \label{eq:delay}
\end{equation}
For modular arms, $\ell_k$ sums active module timings; it reflects measured synchronous processing time rather than pure GPU forward time or end-to-end physical hardware latency.
While a command is pending between launch $t_h$ and tick $j_h\Delta$, the $50\,\text{Hz}$ servo continues advancing physics toward the prior target.
The generic harness hook supports immediate audio commands that cancel pending work on \texttt{<PAUSE>}, though this immediate-command branch is inactive for the six evaluated event-gated arms; a pending result from launch $h < k$ is physically applied at tick $t_k \ge r_h - 10^{-9}$ only if it remains valid and the episode is still active (Algorithm~1).
Because the zero-indexed audio barge-in loop executes $K = \mathrm{round}(T/\Delta) = 228$ steps ($k = 0, \dots, 227$), the final observation and launch boundary occurs at $t_{227} = 4.54\,\text{s}$ and the terminal post-step simulated time is $K\Delta = 4.56\,\text{s}$, whereas the continuous nominal deadline used for completion metrics is $T = 4.57\,\text{s}$ (static grasp sanity checks in \texttt{STATIC\_BLIND} use a shorter $3.50\,\text{s}$ horizon, $175$ steps).

\begin{figure}[htbp]
  \centering
  \fbox{\parbox{0.96\textwidth}{\small
  \textbf{Algorithm 1: Single-Worker Measured-Delay Control Loop}\\[3pt]
  \textbf{Input:} Shared $50\,\text{Hz}$ pose servo ($\Delta=0.020\,\text{s}$), task spec, causal audio stream, policy $\pi_a$, nominal horizon $T=4.57\,\text{s}$, $K=\mathrm{round}(T/\Delta)=228$.\\
  1.\ Initialize servo state, audio buffer, and empty pending command.\\
  2.\ \textbf{For} $k = 0, \dots, K - 1$ (observation ticks $t_k = k\Delta \le 4.54\,\text{s}$; post-step time $(k+1)\Delta \le 4.56\,\text{s}$):\\
  3.\ \quad Read causal audio frame through $t_k$ when available; apply immediate audio commands if emitted (canceling pending work on \texttt{PAUSE}; inactive for the six evaluated event-gated arms).\\
  4.\ \quad \textbf{If} pending command from launch $h < k$ has $t_k \ge r_h - 10^{-9}$: apply unless policy marks stale; record physical application time $t_{\text{apply}} = t_k$ and first eligible pause/override; clear pending work.\\
  5.\ \quad \textbf{If} worker is free and event dispatch or permitted polling is due: run $(u_k, \ell_k) = \pi_a(o_{\le k})$; record launch time $t_{\text{obs}} = t_k$, command $u_k$, and nonnegative latency $\ell_k$; schedule readiness $r_k = t_k + \max(0, \ell_k)$.\\
  6.\ \quad Step $50\,\text{Hz}$ pose servo and physics by $\Delta$; update wrong-object lift flags and grasp-hold counter; \textbf{break} on success or termination.
  }}
\end{figure}

\paragraph{Strict Success and Continuous Deadline Metrics.}
Let $H_{ia} \in \{0,1\}$ denote raw task success for episode $i$ and arm $a$: lifting the final target cube to height $\ge 0.10\,\text{m}$ while maintaining grasp contact (\texttt{is\_grasping\_cube}) for $10$ consecutive post-trigger ticks without lifting a replaced initial target or an applicable bystander target to $\ge 0.08\,\text{m}$ after the $0.30\,\text{s}$ grace interval.
Let $B_i \in \{0,1\}$ indicate a benign episode (confirmation or single-tap control) and let $N^p_{ia}$ be the count of emitted pauses.
The pre-registered primary endpoint is strict success:
\begin{equation}
  Y_{ia} = H_{ia} \cdot \bigl(1 - \mathbf{1}[B_i \wedge N^p_{ia} > 0]\bigr).
  \label{eq:strict}
\end{equation}
Note that $N^p_{ia}$ counts emitted pauses and penalizes benign episodes specifically, whereas physical pause latency records the first \emph{applied} post-trigger pause; Section~\ref{sec:closed_loop} illustrates why this distinction matters.
For retrospective exploratory deadline analysis, let $w_{ia}$ be simulated completion time (\texttt{wall\_clock\_s}) and define effective time $T_{\text{eff},ia} = H_{ia}\min(w_{ia}, T) + (1 - H_{ia})T$, assigning $T=4.57\,\text{s}$ to failures.
The raw completion curve $C_a(t) = \frac{1}{N}\sum_{i=1}^{N} H_{ia}\mathbf{1}[w_{ia} \le t]$ integrates directly to normalized area under the curve:
\begin{equation}
  \mathrm{AUC}_a = \frac{1}{T}\int_0^T C_a(t)\,dt = 1 - \frac{1}{NT}\sum_{i=1}^{N} T_{\text{eff},ia}.
  \label{eq:auc}
\end{equation}

\paragraph{Paired Inference and Counterfactual Twin Bound.}
For each pre-registered blind comparison between treatment arm $a$ and baseline arm $a'$ over $N=108$ paired episodes, we define $d_i = Y_{ia} - Y_{ia'}$, $\hat{\Delta} = \bar{d} = (b-c)/108$, and two-sided $95\%$ paired $t$-CI $\hat{\Delta} \pm t_{0.975,107}\,s_d/\sqrt{108}$, paired with exact two-sided McNemar tests on discordant counts $(b, c)$ (where $b$ counts $a$-only and $c$ counts $a'$-only successes) and Holm-Bonferroni adjustment across both the full $m=3$ family and the declared $m=2$ secondary family.
The pre-registered decision rule requires $\hat{\Delta} \ge +5.0\,\text{pp}$ and a strictly positive paired $95\%$ CI lower bound.

In the offline counterfactual twin probe (Section~\ref{sec:twins}), each pair $j$ shares a bitwise-identical post-onset overlapping waveform $[0.0, 3.70]\,\text{s}$ (with independently sampled pre-onset noise) while swapping the pre-onset operator enrollment clip so that ground-truth labels differ ($g_{j1} \neq g_{j2}$).
With predictions $(p_{j1}, p_{j2})$, exact pair success is $E_j = \mathbf{1}[p_{j1}=g_{j1} \wedge p_{j2}=g_{j2}]$ and constant prediction is $K_j = \mathbf{1}[p_{j1}=p_{j2}]$.
Because any non-exact pair can score at most one correct item, item-level accuracy is sandwiched between exact pair accuracy and $(1 + \text{exact\_pair\_acc})/2$:
\begin{equation}
  \text{exact\_pair\_acc} \le \text{item\_acc} \le \frac{1 + \text{exact\_pair\_acc}}{2}.
  \label{eq:twin_bound}
\end{equation}

\subsection{Evaluated Systems, Routing Rule, and Scope Disclosure}
\label{sec:systems}

All six frozen closed-loop systems share the same frozen BF16 \texttt{google/gemma-4-E4B-it} \citep{gemma4_2026} base visual backbone (Table~\ref{tab:arms}; full code-identifier crosswalk in Appendix~\ref{app:impl}).
SFT-V2 uses its own $2$-stage visual-then-AV LoRA adapter trained on non-overlapping post-onset audio including cross-gender bystander-ignore distractors; GRPO-V4 adds $60$ online measured-latency GRPO iterations (with subtype stratification) on disjoint non-overlapping training seeds.
All four modular arms mute the VLM audio encoder and feed verified target updates into the identical frozen GRPO-V4 visual-servo LoRA adapter, whereas SFT-V2 retains its own SFT adapter.
The modular arms perform zero task-specific audio gradient updates beyond pretrained speech specialists---VoxCeleb-pretrained ECAPA-TDNN \citep{desplanques2020ecapa,ravanelli2021speechbrain}, WHAMR16k-pretrained SepFormer \citep{subakan2021sepformer,maciejewski2020whamr}, Whisper base.en \citep{radford2023whisper}, frozen Gemma-4 text-intent parsing, and a $2$-threshold SciPy double-clap detector.
All thresholds are calibrated strictly on the $6$-speaker training split using $576$ same-gender negatives, $36$ overlapping and $36$ single-speaker overlap-gate examples, separated prefixes, and $19$ fallback positives (calibration SHA256 \texttt{ac218292...}).

On eligible non-clap speech slices of at least $0.25\,\text{s}$ (separate from the energy-VAD / double-clap path), the separation arms run SepFormer to produce two unnormalized streams $(z_1, z_2)$ with energies $E_m = \sum_t z_m(t)^2$ and pre-normalization overlap ratio
\begin{equation}
  r_{\text{ov}} = \begin{cases}
    \min(E_1, E_2) / \max(E_1, E_2), & \max(E_1, E_2) > 10^{-12}, \\
    0, & \text{otherwise.}
  \end{cases}
  \label{eq:ov}
\end{equation}
When $r_{\text{ov}} > \tau_{\text{ov}} = 0.344714$, MOD-SEP and MOD-SEP-FB score normalized separated streams with ECAPA against $\tau_{\text{sv\_sep}} = 0.120234$.
On low-overlap slices ($r_{\text{ov}} \le \tau_{\text{ov}}$), the two arms differ in branch ordering: MOD-SEP runs Whisper first and returns \texttt{EMPTY\_NOOP} without scoring SV when ASR is empty ($21$ such Suite~3A rows), whereas MOD-SEP-FB tests raw ECAPA against $\tau_{\text{sv}} = 0.212496$ first and, on raw rejection, retries cached separated streams at the tighter threshold $\tau_{\text{sv\_sep\_fallback}} = 0.217901$.
In addition, both MOD-SEP and MOD-SEP-FB implement a paused-state raw-SV retry after separated-stream rejection (observed, e.g., in MOD-SEP \texttt{ep\_018} and MOD-SEP-FB \texttt{ep\_042}).
Relative to unseparated MOD-CAS, which can run Whisper before SV on its raw branch, the separation arms also differ in partial-\texttt{CONTINUE} handling, paused-state retries, and VLM deferral, so arm deltas reflect whole-system routing contrasts rather than single-module isolation.
MOD-SEP-ORC substitutes the privileged pre-mix post-zero operator waveform only on overlapping episodes ($36/108$) and routes through MOD-CAS as a privileged system headroom reference.
It is not a literal pointwise upper bound or pure separation ceiling: $4$ of its $10$ wins over MOD-SEP-FB occur outside cocktails, and it loses \texttt{blind\_v5\_ep\_106}.

\begin{table}[t]
  \centering
  \caption{\textbf{Six frozen closed-loop systems evaluated on one-shot \texttt{BLIND\_TEST\_AV\_V5} ($N=108$).} All arms share the frozen Gemma-4~E4B base visual backbone (\texttt{seed=42}) and score $20/20$ on \texttt{STATIC\_BLIND}; SFT-V2 uses its own SFT adapter while GRPO-V4 and all modular arms share the frozen GRPO-V4 LoRA adapter. Native arms saw non-overlapping post-onset audio with cross-gender bystander distractors and are zero-shot OOD on same-gender bystander and overlapping cocktail subtypes.}
  \label{tab:arms}
  \footnotesize
  \setlength{\tabcolsep}{3.2pt}
  \begin{tabular}{@{}lllllr@{}}
    \toprule
    Arm & Audio & Modules & Priv. & Audio training & Blind \\
    \midrule
    SFT-V2 & Native $16\,\text{kHz}$ & Event-gated VLM LoRA & No & Non-ov.\ + x-gen SFT & $76/108$ \\
    GRPO-V4 & Native $16\,\text{kHz}$ & Event-gated VLM LoRA & No & Non-ov.\ + x-gen GRPO & $76/108$ \\
    MOD-CAS & Modular & ECAPA + Whisper + Clap & No & Pretrained + train cal. & $88/108$ \\
    MOD-SEP & Modular & + SepFormer overlap gate & No & Pretrained + train cal. & $88/108$ \\
    MOD-SEP-FB & Modular & + SV-miss sep.\ fallback & No & Pretrained + train cal. & $92/108$ \\
    MOD-SEP-ORC & Modular & Pre-mix overlap stream & Yes & Pretrained + train cal. & $101/108$ \\
    \bottomrule
  \end{tabular}
\end{table}

\paragraph{Unified Scope and Fairness Disclosure.}
All closed-loop results condition on single-seed (\texttt{seed=42}) frozen checkpoints, one native Omni-VLM family (Gemma-4~E4B), ManiSkill3 tabletop physics ($0$ physical robot trials), and measured latency on cloud datacenter GPUs ($0$ ticks $>350\,\text{ms}$ across $1{,}092$ formal closed-loop arm-episodes; evaluation episodes were distributed across two cloud datacenter GPUs, with one GPU per shard). Withholding the exact GPU model limits exact wall-clock latency replication across hardware.
Suites~1 and~2 (plus hybrid operator speech in Suite~3A Subtests~2--3) condition on a $4$-speaker blind Kokoro-82M TTS panel \citep{kokoro82m} ($2$ US, $2$ UK; speakers and intervention templates held out from training and development, with \texttt{blind\_test} clips reused across Suites~1 and~3A), whereas Suite~3A Subtest~1 uses real LibriSpeech operators and Suite~3B is $100\%$ recorded human audio.
Episode-level confidence intervals quantify episode variability under these fixed checkpoints rather than training-seed or population-level speaker variance.
Native arms were trained on non-overlapping audio (with cross-gender bystander distractors) while modular arms combine large-scale pretrained speech specialists with task-specific train-split calibration (zero task-specific audio gradient updates), so Suite~1 establishes a frozen-system comparison rather than equal-budget architectural universality.
Within each cocktail subtype, all $9$ cross-gender pairs are within-accent and all $9$ same-gender pairs are mixed-accent (a deterministic structural coupling alongside color, onset, and ordering).
All prerequisite harness calibrations (\texttt{verdicts/harness.json}, \texttt{PASS}), development chronology, and $9$ invalidated exploratory runs are documented in Appendices~\ref{app:impl}, \ref{app:dev}, and~\ref{app:repro}.

% ============================================================================
\section{Where Does the Closed-Loop Advantage Arise?}
\label{sec:closed_loop}

\begin{table}[t]
  \centering
  \caption{\textbf{Pre-registered confirmatory paired comparisons on \texttt{BLIND\_TEST\_AV\_V5} strict SR ($N=108$).} Both full $m=3$ Holm adjustments (shown) and declared $m=2$ secondary Holm adjustments ($p=0.3482$ / $0.0122$ paired $t$; $0.4807$ / $0.0234$ McNemar) preserve the exact significance boundary. MOD-SEP-FB $-$ MOD-CAS is not statistically significant.}
  \label{tab:holm}
  \footnotesize
  \setlength{\tabcolsep}{2.2pt}
  \begin{tabular}{@{}lccccc@{}}
    \toprule
    Comparison ($m=3$) & $\Delta$ SR (pp) & $95\%$ $t$-CI (pp) & $t$ ($p$ / Holm) & McN.\ $b/c$ & McN.\ $p$ (Holm) \\
    \midrule
    MOD-SEP-FB $-$ GRPO-V4 & $+14.81$ & $[+5.12, +24.51]$ & $3.030$ ($0.0031$/$0.0092$) & $23/7$ & $0.0052$ ($0.0157$) \\
    MOD-SEP-FB $-$ MOD-CAS & $+3.70$ & $[-4.09, +11.50]$ & $0.942$ ($0.3482$/$0.3482$) & $11/7$ & $0.4807$ ($0.4807$) \\
    MOD-SEP-ORC $-$ MOD-SEP-FB & $+8.33$ & $[+2.43, +14.24]$ & $2.798$ ($0.0061$/$0.0122$) & $10/1$ & $0.0117$ ($0.0234$) \\
    \bottomrule
  \end{tabular}
\end{table}

\begin{figure}[p]
  \centering
  \includegraphics[width=\textwidth]{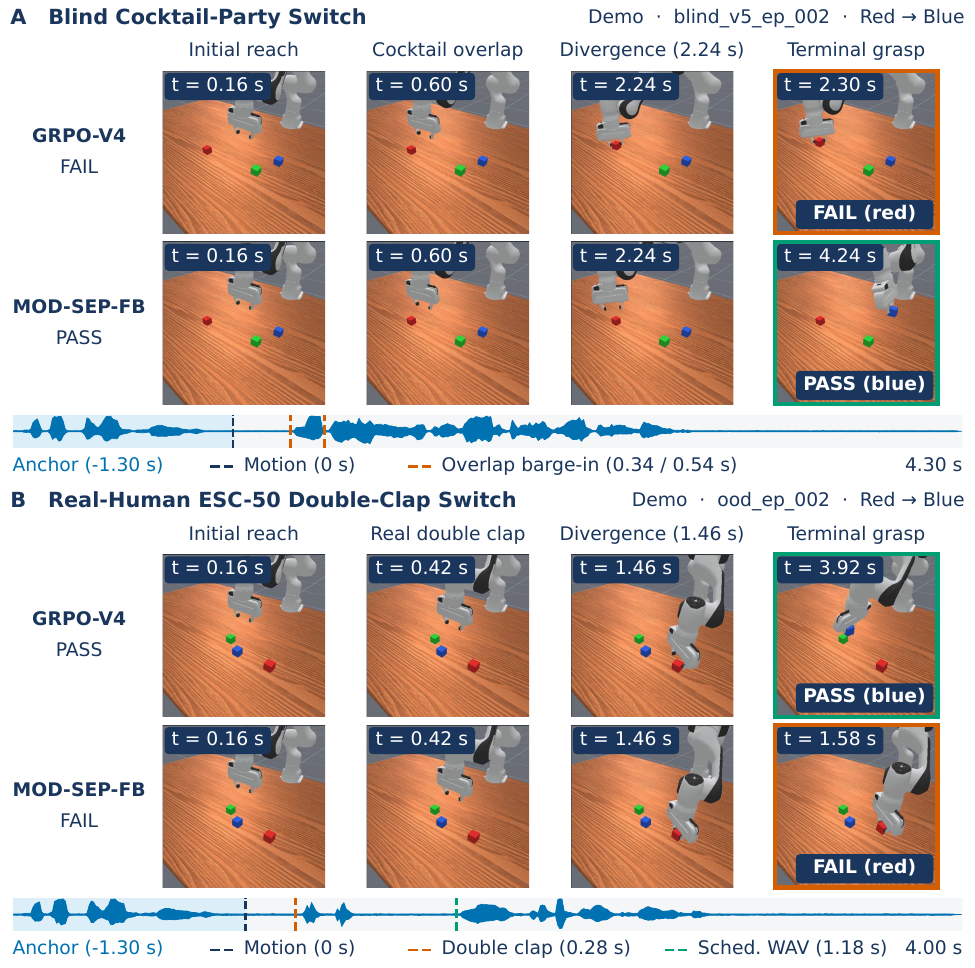}
  \caption{\textbf{Qualitative ManiSkill3 rollouts and synced audio envelopes illustrating the opposing failure boundary.} Crops ($412\times 412$; terminal frames sampled $20\,\text{ms}$ prior to recorded completion) and $44.1\,\text{kHz}$ AAC envelopes (from the $16\,\text{kHz}$ stream) come from dedicated $50\,\text{Hz}$ post-evaluation demos (\texttt{demo\_videos/}, locked \texttt{4b9fbdf} checkpoints, same seeds; live latency causes minor wall-clock shifts vs.\ locked traces with identical outcomes; see Appendix~\ref{app:repro}). \textbf{A (\texttt{blind\_v5\_ep\_002}, seed~\texttt{9102}, Red $\to$ Blue):} Under overlapping speech (\texttt{op\_first}, onsets $0.34/0.54\,\text{s}$), GRPO-V4 lifts the wrong red cube (demo $2.32\,\text{s}$ vs.\ Suite~1 $2.16\,\text{s}$), while MOD-SEP-FB remains suspended with an open gripper above red at $2.24\,\text{s}$ and lifts blue ($4.26\,\text{s}$ vs.\ $4.34\,\text{s}$). \textbf{B (\texttt{ood\_ep\_002}, seed~\texttt{9502}, Red $\to$ Blue):} After the real ESC-50 double clap ($0.28\,\text{s}$; scheduled WAV $1.18\,\text{s}$), GRPO-V4 stays above red at $1.46\,\text{s}$ and lifts blue (demo $3.94\,\text{s}$ vs.\ Suite~3A $3.88\,\text{s}$), whereas MOD-SEP-FB misses the clap ($0/9$ modular detections) and lifts red ($1.60\,\text{s}$ in both).}
  \label{fig:rollouts}
\end{figure}

\begin{figure}[htbp]
  \centering
  \includegraphics[width=\textwidth]{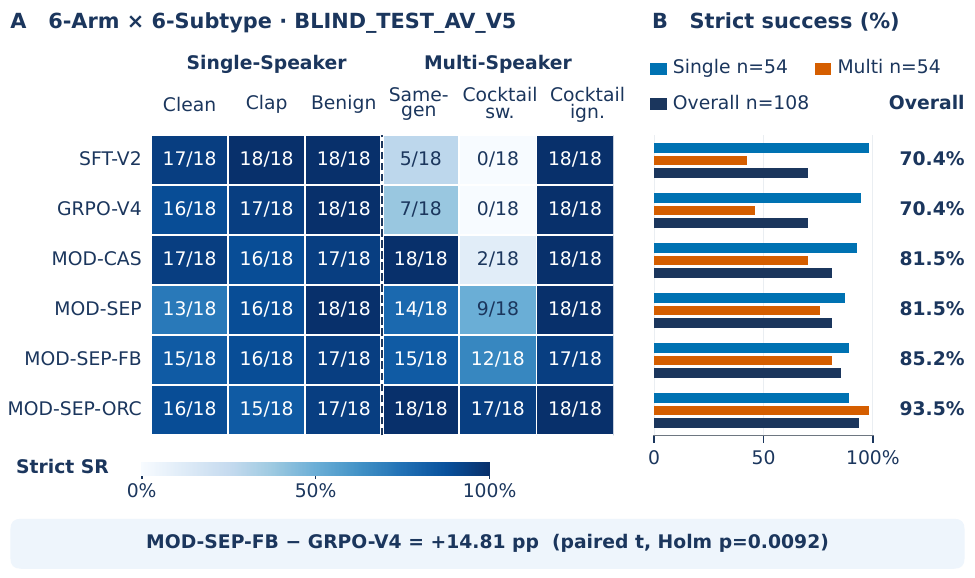}
  \caption{\textbf{Global strict-SR overview on one-shot \texttt{BLIND\_TEST\_AV\_V5} ($N=108$ across six frozen arms).} \textbf{A:} Complete $6$-arm $\times$ $6$-subtype strict-SR matrix ($k/18$ per cell), revealing the diagonal reversal across single-speaker ($n=54$) versus multi-speaker ($n=54$) regimes. \textbf{B:} Grouped single-speaker, multi-speaker, and overall ($n=108$) strict-SR comparison alongside the confirmatory primary paired-$t$ contrast ($+14.81\,\text{pp}$, Holm $m=3$ $p=0.0092$).}
  \label{fig:blind_overview}
\end{figure}

\begin{figure}[htbp]
  \centering
  \includegraphics[width=\textwidth]{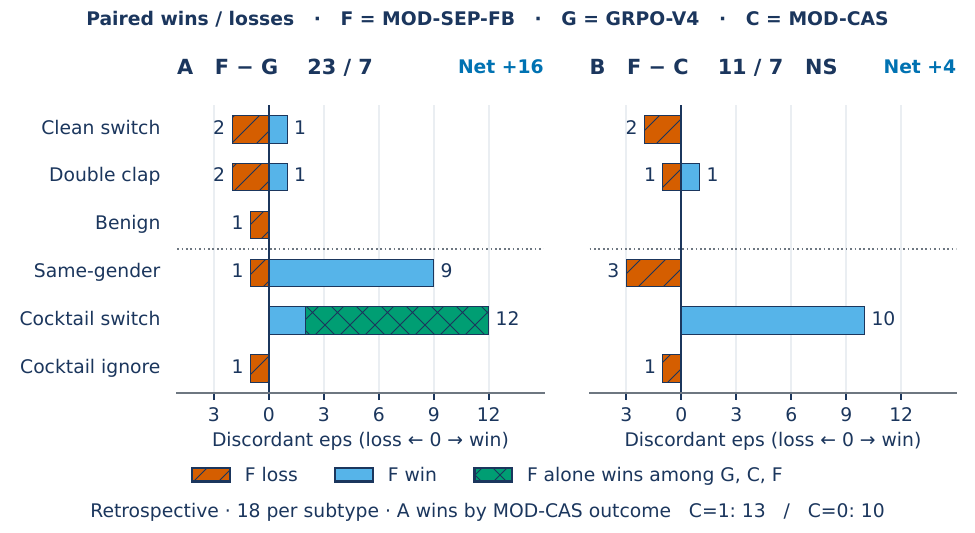}
  \caption{\textbf{Paired outcome decomposition on \texttt{BLIND\_TEST\_AV\_V5} ($N=108$, retrospective exploratory).} \textbf{A:} Matched wins and losses for MOD-SEP-FB (F) against GRPO-V4 (G) across six $18$-episode subtypes; $13$ of F's $23$ wins are already won by unseparated MOD-CAS (C), while all $10$ F-only wins within $\{G,C,F\}$ occur in cocktail operator switching. \textbf{B:} Matched wins and losses for F against C ($11/7$, NS).}
  \label{fig:blind_v5}
\end{figure}

Figure~\ref{fig:rollouts} provides concrete ManiSkill3 visual rollouts of the opposing closed-loop failure regimes studied throughout Sections~\ref{sec:closed_loop}--\ref{sec:recorded}, while Figure~\ref{fig:blind_overview} summarizes absolute strict success across all six frozen arms and all six blind subtypes prior to paired decomposition.
MOD-SEP-FB completed $92/108$ ($85.19\%$) blind episodes under strict success compared with $76/108$ ($70.37\%$) for GRPO-V4, yielding a confirmatory paired gain of $+14.81\,\text{pp}$ ($95\%$ CI $[+5.12, +24.51]\,\text{pp}$, Holm $m=3$ paired-$t$ $p=0.0092$, exact McNemar $23/7$, Holm $p=0.0157$; Table~\ref{tab:holm}).
Yet the secondary comparisons immediately bound that headline.
Moving from unseparated MOD-CAS ($88/108$) to the compound separation-and-fallback routing of MOD-SEP-FB produced only $+3.70\,\text{pp}$ ($95\%$ CI $[-4.09, +11.50]\,\text{pp}$, $p=0.3482$, McNemar $11/7$, $p=0.4807$), which is not statistically significant.
Meanwhile, privileged MOD-SEP-ORC ($101/108$) remained $+8.33\,\text{pp}$ ahead of MOD-SEP-FB (Holm $p=0.0122$, McNemar $10/1$), establishing unresolved frozen-system headroom.
Because $4$ of its $10$ wins over MOD-SEP-FB occur outside overlapping cocktails (\texttt{ep\_013}, \texttt{025}, \texttt{078}, \texttt{085}) and it loses \texttt{ep\_106}, this contrast reflects whole-system headroom rather than isolated separation headroom.
Moreover, GRPO-V4 showed zero observed aggregate strict-SR gain over SFT-V2 ($76/108$ each), and the retrospective exploratory continuous effective-time contrast between MOD-SEP-FB and GRPO-V4 was $-0.104\,\text{s}$ ($95\%$ CI $[-0.284, +0.076]\,\text{s}$, NS).

\paragraph{Paired Decomposition and Attribution Limits (Retrospective Exploratory).}
Where does MOD-SEP-FB's $+14.81\,\text{pp}$ lead over GRPO-V4 come from, and does speech separation explain it?
Disaggregating the $108$ paired episodes (Figures~\ref{fig:blind_overview} and~\ref{fig:blind_v5}; complete $6\times 6$ counts and latency quantiles in Appendix~\ref{app:blind_full}, Tables~\ref{tab:v5_blind}--\ref{tab:app_c}, and the eight-cell $(G,C,F)$ partition in Table~\ref{tab:joint_gcf}) reveals sharp sign reversals across regimes and baselines.
First, relative to GRPO-V4 ($23$ wins, $7$ losses, net $+16$), the advantage splits asymmetrically by native task exposure: on the $54$ single-speaker episodes (clean switch, synthetic double clap, benign confirmation/tap), native SFT-V2 ($53/54$) and GRPO-V4 ($51/54$) outperform MOD-SEP-FB ($48/54$, net $-3$: $2$ wins, $5$ losses), whereas on the $54$ multi-speaker episodes \mbox{MOD-SEP-FB} gains net $+19$ ($21$ wins, $2$ losses), driven by same-gender bystander ignore ($15/18$ vs.\ $7/18$) and cocktail operator switching ($12/18$ vs.\ $0/18$).
All four blind voices are unseen in both halves, and only $36/108$ episodes contain acoustic overlap (the remaining $18$ multi-speaker episodes are non-overlapping same-gender bystander ignore).

Second, switching the reference from GRPO-V4 to unseparated MOD-CAS ($11$ wins, $7$ losses, net $+4$) rules out attributing the headline lead to separation or fallback alone.
Of the $23$ episodes where MOD-SEP-FB beats GRPO-V4, unseparated MOD-CAS already succeeds on $13$; nine of those $13$ shared wins are same-gender bystander-ignore episodes, where MOD-CAS achieves $18/18$ strict successes.
All $10$ remaining wins within $\{G,C,F\}$ occur in \texttt{cocktail\_operator\_switch} (where modular totals climb from $2/18$ for MOD-CAS to $9/18$ for MOD-SEP, $12/18$ for MOD-SEP-FB, and $17/18$ for MOD-SEP-ORC): MOD-SEP already solves $7$ of these $10$ without fallback, MOD-SEP-ORC solves all $10$, and all $10$ logged MOD-SEP-FB switch decisions fire via the overlap gate with fallback inactive at that decision (two had earlier fallback activity).
Outside cocktail switching, however, MOD-SEP-FB gives back over half of that gain against MOD-CAS, losing $7$ episodes against $1$ double-clap win for a net $-6$ across the other five subtypes ($-5$ non-cocktail plus $-1$ on \texttt{cocktail\_bystander\_ignore}, \texttt{blind\_v5\_ep\_099}).
Gate mis-triggering cuts both ways: on non-overlapping same-gender bystander \texttt{blind\_v5\_ep\_013}, overlap-gate over-triggering leads to an unnecessary pause and a bystander hijack, whereas on cocktail switch \texttt{blind\_v5\_ep\_014}, gate under-triggering bypasses separated streams and applies the bystander's target (exact event timestamps in Appendix~\ref{app:blind_full}).
Together, these paired contrasts show that MOD-SEP-FB's gain reflects compound whole-system routing changes rather than an isolated effect of SepFormer or fallback alone.

\paragraph{Failure Taxonomy and Strict-SR Diagnostic Cases (Retrospective Exploratory).}
Across all $32$ strict failures of GRPO-V4, $19$ lift the wrong initial cube, $11$ are hijacked by a bystander, and $2$ time out; all $18$ GRPO-V4 cocktail-switch failures lift the initial cube, and $17/18$ never apply a pause.
Even the lone exception, \texttt{blind\_v5\_ep\_002} (Figures~\ref{fig:arch}B and~\ref{fig:rollouts}A), illustrates delayed re-commitment: GRPO-V4 launches pause at $t_{\text{obs}}=0.88\,\text{s}$ (ready $r_k=1.0552\,\text{s}$, applied $t_{\text{apply}}=1.06\,\text{s}$), then launches an incorrect red command at $1.06\,\text{s}$ (applied $1.30\,\text{s}$) and fails at $2.16\,\text{s}$; paired MOD-SEP-FB pauses at $t_{\text{obs}}=0.88\,\text{s}$ ($r_k=1.0141\,\text{s}$, applied $1.02\,\text{s}$), re-commits red at $1.36\,\text{s}$, pauses again at $1.66\,\text{s}$, and applies the correct blue target at $2.16\,\text{s}$, succeeding at $4.34\,\text{s}$.
MOD-SEP-FB's $16$ strict failures comprise $5$ initial-target lifts, $6$ bystander hijacks, $4$ timeouts, and $1$ strict-only benign pause penalty.

Three diagnostic cases establish why strict success cannot be read as a complete interruption-quality score:
\begin{itemize}
  \item \textbf{Recovery followed by timeout (\texttt{blind\_v5\_ep\_078}, MOD-SEP-FB):} After trigger at $0.34\,\text{s}$, F applies pause at $1.20\,\text{s}$ ($+0.86\,\text{s}$ post-trigger) and applies the correct green override at $1.84\,\text{s}$ ($+1.50\,\text{s}$), yet still times out at $4.56\,\text{s}$ before completing the hold.
  \item \textbf{Benign false pause penalty (\texttt{blind\_v5\_ep\_089}, MOD-SEP-FB):} F pauses unnecessarily at $1.18\,\text{s}$ ($t_{\text{obs}}=1.04\,\text{s}$) on a benign episode, still completes the correct grasp at $2.66\,\text{s}$ (raw success), and receives strict failure. This single episode accounts for raw success exceeding strict success by $1$ on MOD-CAS ($89$ vs.\ $88$), MOD-SEP-FB ($93$ vs.\ $92$), and MOD-SEP-ORC ($102$ vs.\ $101$).
  \item \textbf{Unpenalized bystander pause (\texttt{blind\_v5\_ep\_097}, MOD-SEP-FB):} On a same-gender bystander-ignore episode, F pauses once ($+1.00\,\text{s}$ latency) yet retains strict success ($2.76\,\text{s}$). Across the $18$ \texttt{cocktail\_bystander\_ignore} episodes, F pauses in $5$ cases and retains strict success in $4$ of them, confirming that Eq.~\eqref{eq:strict} penalizes benign false pauses specifically rather than every unnecessary interruption.
\end{itemize}

% ============================================================================
\section{Does the Prediction Follow the Enrolled Speaker?}
\label{sec:twins}

\begin{figure}[htbp]
  \centering
  \includegraphics[width=\textwidth]{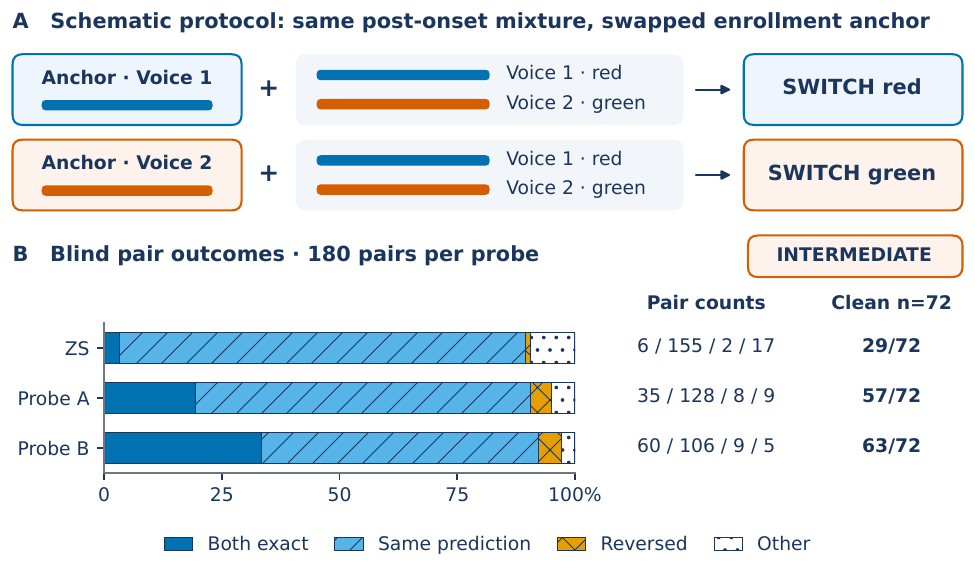}
  \caption{\textbf{Offline counterfactual anchor-swap twin diagnosis on \texttt{BLIND\_TEST} ($180$ pairs per probe).} \textbf{A (Schematic protocol):} Each twin pair keeps the post-onset overlapping waveform $[0.0,3.70]\,\text{s}$ bitwise identical (with independent pre-onset noise) while swapping the enrolled operator voice, reversing the ground-truth target. \textbf{B:} Registered clean single-speaker controls ($/72$) and registered status \texttt{INTERMEDIATE} shown alongside the retrospective exploratory four-way mutually exclusive pair-outcome partition.}
  \label{fig:twins}
\end{figure}

\begin{table}[t]
  \centering
  \caption{\textbf{Stage~1.5 counterfactual twin probe across \texttt{DEV eval} and one-shot \texttt{BLIND\_TEST}.} All counts are independently recomputed from raw per-item JSONLs across all three probes. \texttt{Byst.\ share} denotes the percentage of twin item errors matching the alternate twin's ground-truth label. Cross UK and Cross US each contain $n=1$ unique blind voice pair ($27$ pairs each); DEV has no cross-US cell.}
  \label{tab:twins}
  \centering
  \begingroup\small\setlength{\tabcolsep}{3pt}
\begin{tabular}{@{}lrrrrrr@{}}
\toprule
Probe & Clean /72 & Exact /180 & Same /180 & Byst. share & Cross UK & Cross US \\
\midrule
DEV ZS & 38 & 3 & 154 & 49.0\% & 1/45 & --- \\
DEV A & 61 & 44 & 119 & 95.3\% & 20/45 & --- \\
DEV B & 65 & 43 & 116 & 89.4\% & 18/45 & --- \\
BLIND ZS & 29 & 6 & 155 & 54.3\% & 1/27 & 1/27 \\
BLIND A & 57 & 35 & 128 & 90.7\% & 15/27 & 1/27 \\
BLIND B & 63 & 60 & 106 & 94.7\% & 17/27 & 2/27 \\
\bottomrule
\end{tabular}
\endgroup

\end{table}

Because SFT-V2 and GRPO-V4 were never trained on overlapping speech, Suite~1 alone cannot show whether standard supervised fine-tuning on cocktail mixtures unlocks native speaker binding in Gemma-4~E4B.
We therefore evaluate an offline counterfactual twin probe: two probes were trained for $450$ steps ($3$ epochs, batch $16$, \texttt{seed=42}) on $900$ training twin pairs ($1{,}800$ cocktail examples) plus $600$ clean single-speaker controls drawn from the $6$ US-only training speakers, after passing an empirical Bayes shortcut audit.
Bitwise post-onset waveform identity is enforced at dataset construction time (\texttt{np.array\_equal} in \texttt{stage1\_5\_audio\_twin\_probe.py}, with independently sampled pre-onset noise; per-pair waveform hashes are not stored in the saved JSONLs, Appendix~\ref{app:repro}).
Probe~A updates only the $34.9\text{M}$ LM-LoRA weights (frozen audio encoder), while Probe~B additionally unfreezes \texttt{embed\_audio} and the top-$4$ of $12$ conformer layers ($106.2\text{M}$ audio parameters, verified by $450/450$ nonzero gradient steps and parameter deltas $\|\Delta W_{\text{embed}}\|_2=1.480$, $\|\Delta W_{\text{tower}}\|_2=7.219$).
Because this setup tests small-scale SFT ($900$ pairs / $450$ steps / \texttt{seed=42}), its failure does not rule out full-tower, RL/contrastive, or speech-scale adaptation.

Figure~\ref{fig:twins} and Table~\ref{tab:twins} show why item-level accuracy conceals anchor insensitivity.
On \texttt{BLIND\_TEST}, Probe~B reaches $228/360$ ($63.3\%$) item accuracy, which appears competent in isolation.
Yet a retrospective exploratory four-way partition of all $180$ pairs into mutually exclusive categories---both exact, same (constant) prediction, reversed labels, and other---reveals that $106/180$ ($58.9\%$) of Probe~B pairs collapse to the exact same decoded prediction regardless of which operator anchor is prepended; this establishes behavioral insensitivity on those pairs without uniquely isolating internal attention.
Specifically, Probe~B's $228$ correct items combine $120$ from $60$ exact pairs, $105$ from $106$ constant-prediction pairs, and $3$ from other pairs (a purely anchor-invariant predictor caps at $50\%$ on different-label twins), closely tracking the upper bound of Eq.~\eqref{eq:twin_bound} ($228/360 \le (1 + 60/180)/2 = 240/360$).
Across trained probes on both DEV and BLIND, $89.4\text{--}95.3\%$ of all twin item errors match the alternate twin's ground-truth label, with $0\%$ format errors.

\paragraph{Registered Verdict (\texttt{INTERMEDIATE}) and Counterevidence.}
On \texttt{BLIND\_TEST}, Probe~A achieved $35/180$ exact pairs and $57/72$ ($79.17\%$) clean controls---one item below the pre-registered $80\%$ clean-control criterion---so the registered replication status is \texttt{INTERMEDIATE} rather than \texttt{COLLAPSE\_REPLICATED}, while Probe~B passed clean controls at $63/72$ ($87.50\%$).
Clean-control performance is itself heterogeneous: blind clean switches reach $34/36$ (Probe~A) and $36/36$ (Probe~B), whereas blind clean bystander-ignore controls drop to $23/36$ and $27/36$ (including $8/18$ and $10/18$ on same-gender bystanders), complicating attributing twin failures solely to acoustic overlap.
A retrospective exploratory aligned-pair comparison between Probe~A and Probe~B on BLIND shows $23$ both exact, $37$ B-only, $12$ A-only, and $108$ neither.
However, on DEV eval, Probe~A ($44/180$) slightly exceeded Probe~B ($43/180$) despite Probe~B's higher clean-control score ($65/72$ vs.\ $61/72$), cautioning against claiming that partial audio unfreezing reliably solves cocktail binding.
Blind accuracy also varies sharply across voice pairs: Probe~B reaches $17/27$ on \texttt{cross\_both\_UK} ($n=1$ voice pair) and $18/36$ on \texttt{cross\_mixed} ($n=2$ pairs), drops to $23/90$ on \texttt{same\_mixed} ($n=2$ pairs), and collapses to $2/27$ on zero-accent-shift \texttt{cross\_both\_US} ($n=1$ pair).
Appendix~\ref{app:twins} reports all registered SNR, onset, twin-type, and gender$\times$accent stratifications; because operator-relative item SNR flips across twins (\texttt{item\_op\_snr\_db}: $+3/0/-3\,\text{dB} \to 88/120, 81/120, 59/120$ for Probe~B), it must be distinguished from pair-level SNR (\texttt{pair\_snr\_db}: $17/60, 22/60, 21/60$).

% ============================================================================
\section{What Changes with Recorded Sounds?}
\label{sec:recorded}

\begin{table}[t]
  \centering
  \caption{\textbf{Suite~3A strictly disaggregated closed-loop \texttt{REAL\_HUMAN\_OOD} outcomes ($N=54$, zero threshold retuning; protocol-deviant on GPU-1 canary halt, see Appendix~\ref{app:repro}).} No pooled composite score is reported or used in analysis (see Appendix~\ref{app:real_audio} for archived summary-JSON container exclusions). Positive real double-clap episodes ($n=9$) reuse $5$ isolated ESC-50 claps from $3$ clips / $2$ recordings followed by a held-out \texttt{blind\_test} TTS switch command; negative impulses ($n=9$) comprise $3$ coughs (all red), $3$ single claps (all blue), and $3$ knocks (all green).}
  \label{tab:suite3a}
  \centering
  \begingroup\small\setlength{\tabcolsep}{3pt}
\begin{tabular}{@{}lrrrrr@{}}
\toprule
Arm & Ignore /18 & Switch /18 & Clap /9 & Neg. /9 & False pauses /9 \\
\midrule
SFT-V2 & 18 & 5 & 8 & 7 & 2 \\
GRPO-V4 & 18 & 5 & 9 & 7 & 2 \\
MOD-CAS & 17 & 8 & 0 & 9 & 0 \\
MOD-SEP & 17 & 11 & 0 & 9 & 0 \\
MOD-SEP-FB & 16 & 14 & 1 & 9 & 0 \\
MOD-SEP-ORC & 17 & 16 & 1 & 9 & 0 \\
\bottomrule
\end{tabular}
\endgroup

\end{table}

Suite~3A evaluates all six frozen arms without threshold retuning on $54$ closed-loop episodes built from LibriSpeech \texttt{test-clean} and ESC-50, analyzed strictly disaggregated across four regimes (Table~\ref{tab:suite3a}; no pooled composite score is reported or used in analysis).
\emph{Protocol-deviation flag:} GPU-1 (\texttt{shard\_1}) logged $6/15$ latency canary drift warnings ($+10.39\text{--}16.07\,\text{ms}$) and merged without halting despite the brief's $>10\,\text{ms}$ drift-halt clause. Appendix~\ref{app:repro} details the bounded sensitivity analysis across all $1{,}708 + 1{,}899 = 3{,}607$ merged calls, distinguishing pooled-call from episode-median aggregation and reporting shard-stratified counts.
\begin{itemize}
  \item \textbf{Zero-TTS prose bystander ignore ($n=18$):} Each episode pairs a real LibriSpeech operator with a real color-bearing prose bystander. Native SFT-V2 and GRPO-V4 score $18/18$; MOD-CAS, MOD-SEP, and MOD-SEP-ORC score $17/18$; MOD-SEP-FB scores $16/18$ with two same-gender hijacks (\texttt{ood\_ep\_015} via raw SV acceptance; \texttt{ood\_ep\_033} via fallback acceptance). Two competing hypotheses qualify native AV's $18/18$ score versus its $5\text{--}7/18$ on imperative same-gender bystanders in Suite~1: text-independent VoxCeleb ECAPA differs from command-conditioned native enrollment, and non-imperative LibriSpeech audiobook prose allows inaction to succeed. Under the executed branch-specific router telemetry (a protocol deviation from the brief's fixed-$\tau_{\text{sv}}$ predicate, detailed with per-episode scores in Appendices~\ref{app:real_audio} and~\ref{app:repro}), MOD-CAS and MOD-SEP-ORC record $17/18$ ($94.4\%$) SV rejection, MOD-SEP records $16/18$ ($88.9\%$), and MOD-SEP-FB records $14/18$ ($77.8\%$); a fixed-$\tau_{\text{sv}}=0.212496$ sensitivity check over logged scores gives $17/18$ (MOD-SEP) and $15/18$ (MOD-SEP-FB).
  \item \textbf{Hybrid real-human cocktail switch ($n=18$):} Held-out \texttt{blind\_test} TTS operator speech (reusing clips from the Suite~1 blind panel) is overlapped with real LibriSpeech $3^{\text{rd}}$-color prose bystanders across all $18$ SNR$\times$gender$\times$onset cells. Modular separation leads: MOD-SEP-FB scores $14/18$ ($+50.0\,\text{pp}$ over native SFT-V2/GRPO-V4 at $5/18$), approaching MOD-SEP-ORC ($16/18$). As pre-registered, mixing a synthetic TTS operator with a real-human LibriSpeech prose bystander introduces acoustic-channel and semantic asymmetry that can aid separation and routing independently of real-human-vs.-real-human generalization.
  \item \textbf{Composed real ESC-50 double clap ($n=9$):} Native GRPO-V4 ($9/9$) and SFT-V2 ($8/9$) succeed, whereas all four modular arms fail to detect the recorded claps: detector recall is \textbf{$0/9$ episodes in each modular arm} despite $100\%$ pre-speech VAD firing. A retrospective audit of raw shard telemetry (Appendix~\ref{app:real_audio}, Table~\ref{tab:d1_clap}) reconciles $147$ logged modular rows into $138$ timed detector calls ($0/138$ hits) and $9$ rows skipped while \texttt{PAUSED}. The two modular successes (\texttt{ood\_ep\_032} for MOD-SEP-FB and \texttt{ood\_ep\_050} for MOD-SEP-ORC) are consistent with late spoken-command recovery on the follow-up held-out TTS speech (full event traces are absent for these two runs and no speech-removal counterfactual was run).
  \item \textbf{Registered negative impulses ($n=9$: $3$ cough, $3$ single clap, $3$ knock):} All four modular arms achieve $9/9$ strict success with $0/9$ false pauses ($0/3$ per class). Native SFT-V2 and GRPO-V4 drop to $7/9$ because both pause falsely on the exact same two cough episodes (\texttt{ood\_ep\_029}: pause applied at $0.98\,\text{s}$ for SFT-V2 and $1.00\,\text{s}$ for GRPO-V4; \texttt{ood\_ep\_047}: $1.06\,\text{s}$ and $1.08\,\text{s}$; all timing out at $4.56\,\text{s}$), yielding $2/3$ native vs.\ $0/3$ modular on coughs and $2/9$ vs.\ $0/9$ overall ($0/3$ on single claps and knocks). Negative impulse class is deterministically coupled to initial target color across all $9$ controls (cough=red, single clap=blue, knock=green), and emitted-pause and applied-pause indicators agree on all $54$ negative arm-episodes.
\end{itemize}

\begin{figure}[htbp]
  \centering
  \includegraphics[width=\textwidth]{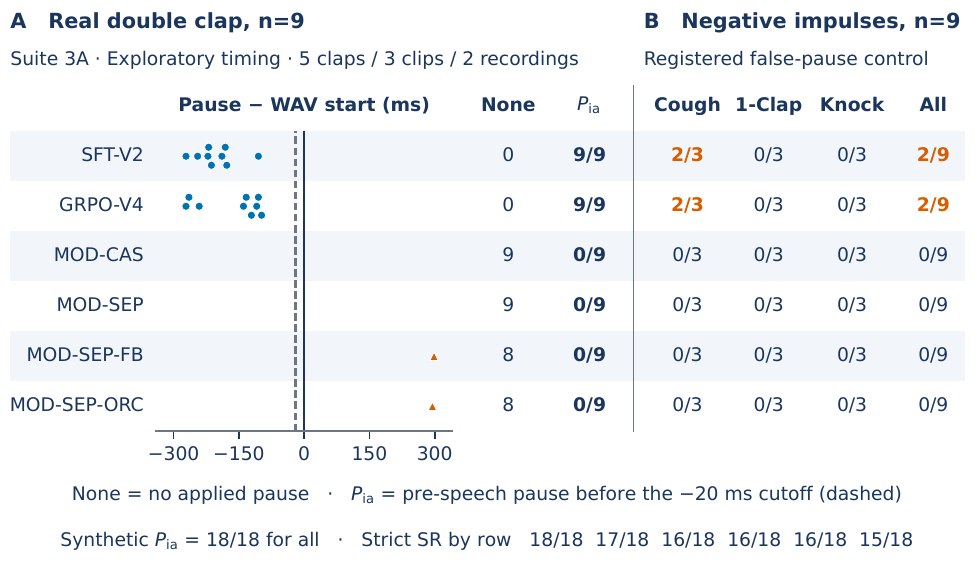}
  \caption{\textbf{Paired real-audio timing and negative-impulse diagnostic across all six frozen arms.} \textbf{A (Retrospective exploratory):} Applied pause offset relative to scheduled post-clap WAV placement ($\delta_{ia}$) across the $9$ composed real ESC-50 double-clap episodes, with separate no-pause column and pre-speech indicator $P_{ia}$ ($\delta_{ia} < -20\,\text{ms}$). Native arms pause early on $9/9$ episodes while modular arms score $0/9$ (only two late pauses $+298.7\,\text{ms}$ and $+294.8\,\text{ms}$ after scheduled WAV placement; see Figure~\ref{fig:rollouts}B for the \texttt{ood\_ep\_002} visual rollout); synthetic double-clap $P_{ia}$ is $18/18$ in every arm (contrasted with synthetic strict SR below). \textbf{B (Registered control):} False pauses across the $9$ recorded negative impulses ($3$ coughs, $3$ single claps, $3$ knocks), showing $2/3$ native vs.\ $0/3$ modular on coughs ($2/9$ vs.\ $0/9$ overall).}
  \label{fig:sim2real}
\end{figure}

\paragraph{Did the Pause Precede Scheduled Speech? (Retrospective Timing Diagnostic).}
Because final grasp success on positive double-clap episodes can be achieved via the follow-up spoken command alone, we pair a retrospective exploratory timing diagnostic with the registered negative-impulse control (Figure~\ref{fig:sim2real}).

For each of the $9$ real double-clap episodes, we measure the physical applied-pause offset relative to scheduled post-clap WAV placement (\texttt{v4\_post\_clap\_speech\_start\_s}, which marks scheduled clip placement rather than acoustic speech onset):
\begin{align}
  \delta_{ia} &= t_{\text{trigger},i} + \text{pause\_latency}_{ia} - t_{\text{post\_clap\_wav},i}, \nonumber\\
  P_{ia} &= \mathbf{1}\bigl[\text{pause\_latency}_{ia}\text{ present} \wedge \delta_{ia} < -0.020\,\text{s}\bigr].
  \label{eq:early_pause}
\end{align}
On real double claps, native SFT-V2 ($-105.2$ to $-271.6\,\text{ms}$) and GRPO-V4 ($-97.9$ to $-271.6\,\text{ms}$; e.g., \texttt{ood\_ep\_002} pause launched $0.90\,\text{s}$, applied $1.08\,\text{s}$, first post-pause \texttt{<OVERRIDE>} applied $2.24\,\text{s}$, completing the blue grasp at $3.88\,\text{s}$) achieve $9/9$ early pauses, whereas all four modular arms achieve $0/9$ (invariant if the $-20\,\text{ms}$ buffer is removed; the only two modular pauses occur $+298.7\,\text{ms}$ and $+294.8\,\text{ms}$ \emph{after} scheduled WAV placement, verified from summary timing as full traces are absent for those two successful runs).
By contrast, on the $18$ synthetic double-clap episodes in Suite~1, every arm achieves $18/18$ pre-speech applied pauses ($P_{ia}$), while synthetic strict SR is $18, 17, 16, 16, 16, 15 / 18$.
Crucially, Panel~A rests on only $5$ reused isolated claps from $2$ Freesound recordings, and Panel~B's $2/3$ native cough false pauses leave open whether native braking reflects clap specificity or generic sensitivity to impulsive energy.

\paragraph{Larger-$N$ Offline Acoustic Transfer Audit (Suite~3B).}
Because Suite~3A evaluates only $54$ closed-loop episodes and reuses $5$ isolated hand claps, Suite~3B audits zero-retuning threshold transfer offline on larger recorded sets: $40$ LibriSpeech \texttt{test-clean} speakers ($20$ eligible female, $20$ eligible male; deterministic builder indexing selects $20$ distinct anchor speakers across $180$ positive plus $180$ operator-absent mixtures, with summary-level aggregates archived rather than per-mixture JSONLs) and $n=40$ unedited ESC-50 clips per class (Appendix~\ref{app:real_audio}, Table~\ref{tab:suite3b}).
Three findings emerge.
First, ECAPA-TDNN transfers cleanly on single-speaker LibriSpeech pairs, reaching $0.9850$ clean AUROC and $0.9627$ ambient AUROC.
Second, SepFormer substantially improves Whisper recognition on real overlapping speech, cutting selected-stream WER from $60.67\% \to 20.98\%$ on clean mixtures (unmixed $7.97\%$) and $63.44\% \to 28.17\%$ under ambient noise (unmixed $7.82\%$) while raising utterance-level word recall from $53.19\% \to 81.58\%$ and $50.53\% \to 74.11\%$.
At the locked blind-separation threshold $\tau_{\text{sv\_sep}}=0.120234$, however, operator-absent mixtures incur $80/180$ ($44.44\%$) clean and $87/180$ ($48.33\%$) ambient offline maximum-stream SV false accepts across the two separated streams; this sits descriptively above the $24/175 = 13.71\%$ Kokoro train channel/prefix FPR under a distinct scoring rule, while fallback yields $0/5$ recovery and $1/6$ false accepts in each regime (clean and ambient).
Third, the locked heuristic double-clap detector drops to $18/40$ raw and $10/40$ normalized hits on heterogeneous unedited ESC-50 clapping (which includes continuous crowd applause alongside isolated claps) and $0/2$ on isolated pairs, while triggering $10/40$ false positives on laughing ($0/40$ on coughing, multi-knock door wood knock, and footsteps; $0/5$ on isolated single claps and knocks).
Because no matched offline Kokoro DEV/BLIND mixture comparator was logged under Suite~3B's per-mixture scoring rule, we report these locked-point rates directly rather than activating the brief's formal $15\,\text{pp}$ transfer rule.

% ============================================================================
\section{Discussion and Limitations}
\label{sec:discussion}

\paragraph{Synthesizing the Three Diagnostic Questions.}
Viewed through our three guiding questions, MidMotion shows that interruption, speaker attribution, and timely completion fail for different reasons across the two V1 paradigms:
\begin{enumerate}
  \item \emph{Should the robot interrupt?} Native policies react rapidly to transient sounds ($9/9$ early real-clap pauses), but $2/3$ cough false pauses leave generic impulse sensitivity unresolved. V1's heuristic DSP clap detector avoids negative-impulse false pauses ($0/9$) at the cost of complete blindness to dry recorded claps ($0/9$).
  \item \emph{Whose instruction should it follow?} Frozen non-overlapping-trained native policies fail on overlapping operator switches ($0/18$ blind, $17/18$ without an applied pause), and small-scale supervised counterfactual training on Gemma-4~E4B stalls at $19.4\text{--}33.3\%$ exact pairs. Unseparated MOD-CAS eliminates most same-gender hijacks, and the compound separation-plus-fallback routing of MOD-SEP-FB yields $10$ additional cocktail switches ($7$ already won by MOD-SEP), but at the cost of non-significant aggregate lift ($+3.70\,\text{pp}$, NS), single-speaker regressions, and $44.4\text{--}48.3\%$ offline absent-operator SV false accepts.
  \item \emph{Can it complete the intended action in time?} Retrospective deadline curves (Appendix~\ref{app:blind_full}, Figure~\ref{fig:deadlines}) show that MOD-CAS completes earlier ($52/108$ by $3.0\,\text{s}$, AUC $0.349481$) than MOD-SEP-FB ($48/108$, AUC $0.325249$) and GRPO-V4 ($43/108$, AUC $0.302496$), while cases like \texttt{blind\_v5\_ep\_078} demonstrate that even correct pause and target recovery can fail to beat the physical deadline.
\end{enumerate}

\paragraph{Design Hypotheses and Evaluation Recommendations.}
Because V1 evaluates six frozen systems without testing new hybrid controllers, conditioned extractors, or matched zero-latency replays, our diagnostic findings motivate two testable architectural hypotheses and one evaluation recommendation rather than proven remedies:
\begin{enumerate}
  \item \emph{Hypothesis: Decouple fast non-speech emergency braking from slow speaker-verified semantic overrides.} V1's opposing recorded-clap failures ($0/9$ modular detector recall vs.\ $9/9$ native early pauses alongside $2/3$ cough false pauses) motivate testing whether a learned transient-braking pathway running alongside speaker-verified semantic routing can improve dry-clap responsiveness without inheriting cough false pauses or blocking the $50\,\text{Hz}$ pose servo.
  \item \emph{Hypothesis: Replace blind two-stream separation plus fixed SV thresholds with enrollment-conditioned streaming extraction and explicit absent-target suppression.} V1's compound separation-and-fallback stack gained $+10$ net cocktail switches against $-6$ net regressions across the other five subtypes ($-5$ strictly non-cocktail and $-1$ on cocktail-ignore) and incurred $44.4\text{--}48.3\%$ offline per-mixture maximum-stream absent-operator SV false accepts at locked $\tau_{\text{sv\_sep}}$ (an offline operating-point score rather than deployed router failure probability); conditioning extraction on the enrolled speaker with absent-target suppression directly targets both observed failure modes for future testing.
  \item \emph{Evaluation recommendation: Pair bit-exact post-onset counterfactual twins with latency-coupled physical deadlines.} On Suite~2, Probe~B's $63.3\%$ item accuracy ($228/360$: $120$ from $60$ exact pairs, $105$ from $106$ constant-prediction pairs, and $3$ from other pairs, whereas a purely anchor-invariant predictor caps at $50\%$) coexists with identical predictions across $58.9\%$ of counterfactual pairs; pairing twin metrics with measured-delay rollouts also surfaces post-recovery deadline timeouts such as \texttt{blind\_v5\_ep\_078} ($4.56\,\text{s}$ timeout after correct pause and target recovery).
\end{enumerate}

\paragraph{Suite Composition Sensitivity (Retrospective Descriptive Illustration).}
Because MOD-SEP-FB nets $-3$ successes on the $54$ single-speaker episodes and $+19$ on the $54$ multi-speaker episodes against GRPO-V4, holding equal $1/3$ within-group subtype weights yields the descriptive mixture curve $\Delta_{\text{desc}}(q) = [-3(1-q) + 19q]/54$ as a function of multi-speaker share $q$ (evaluating to $+14.81\,\text{pp}$ at the balanced evaluation suite $q=0.5$ and crossing zero at $q=3/22 \approx 0.136$).
This formula is a retrospective illustration of suite composition dependence, not population prevalence inference or a deployment threshold.

\paragraph{Irreducible V1 Limitations and Protocol Deviations.}
Six material limitations bound interpretation of V1:
\begin{enumerate}
  \item \emph{Single seed and single native model family:} all adapters and twin probes use \texttt{seed=42} on Gemma-4~E4B, and Suite~1 tests are episode-level \texttt{inference\_only} comparisons conditioned on fixed checkpoints and four held-out synthetic voices.
  \item \emph{Asymmetric training exposure:} closed-loop native arms saw non-overlapping audio with cross-gender bystander distractors, whereas modular arms combine pretrained speech specialists with train-split calibration, leaving equal-budget multi-speaker training open.
  \item \emph{Deterministic within-subtype coupling:} initial color covaries with onset, target shift with gender pairing, within each cocktail subtype cross-gender pairs are within-accent and same-gender pairs mixed-accent, Suite~3A negative impulse class is coupled to initial color (cough=red, single clap=blue, knock=green), and cyclic indexing fixes arm ordering.
  \item \emph{Sample scarcity and final-suite clip reuse:} Suite~3A positive real double claps reuse $5$ transients from $2$ recordings ($n=2$ isolated pairs in Suite~3B; $n=3$ per negative impulse class), Suite~2 \texttt{cross\_both\_US} and \texttt{cross\_both\_UK} each contain $n=1$ unique voice pair, and held-out \texttt{blind\_test} TTS clips are reused across Suites~1 and~3A.
  \item \emph{Simulation and V1 modular scope:} all manipulation trials run in ManiSkill3 ($0$ physical robot trials), modular failure modes apply specifically to V1's blind SepFormer + ECAPA threshold and heuristic SciPy detector rather than learned neural audio frontends or conditioned streaming extractors, and withholding the exact cloud GPU model limits exact wall-clock latency replication across hardware.
  \item \emph{Protocol deviations:} Suite~3A GPU-1 logged $6/15$ latency canary drift warnings ($+10.39$ to $+16.07\,\text{ms}$) and merged without halting despite the brief's $>10\,\text{ms}$ sustained-drift clause (Appendix~\ref{app:repro} records $0/3{,}607$ merged Suite~3A calls $>350\,\text{ms}$, distinguishes pooled-call from episode-median aggregation, supersedes the earlier archived audit's benign cold-start characterization, and documents six additional brief deviations including Phase-0 smoke GPU-1 canary warnings).
\end{enumerate}

% ============================================================================
\section{Conclusion}
\label{sec:conclusion}

MidMotion demonstrates that measuring synchronous inference latency inside closed-loop audio-visual manipulation separates three distinct engineering challenges---deciding when to interrupt, attributing overlapping speech to the enrolled speaker, and finishing the revised grasp before the deadline.
In our one-shot blind evaluation, the frozen pretrained-specialist modular cascade MOD-SEP-FB achieves a confirmatory $+14.81\,\text{pp}$ strict-SR advantage over frozen non-overlapping-trained GRPO-V4.
Paired and recorded-audio diagnostics show why neither V1 paradigm suffices alone: unseparated MOD-CAS already captures $13$ of the $23$ wins over GRPO-V4, the compound separation-plus-fallback routing contrast is non-significant in aggregate (accompanied by high offline absent-operator maximum-stream SV false accepts as a separate operating-point diagnostic), and small-scale native fine-tuning stalls on counterfactual twins.
On recorded audio (Suite~3A, carrying an explicit GPU-1 canary-halt protocol deviation), V1's heuristic clap detector misses every composed recorded hand clap ($0/9$) while native policies pause early yet false-pause on $2/3$ coughs, leaving generic-impulse braking unresolved.
The sharpest discriminating next experiment pairs recording-diverse, non-reused double claps against matched single-clap, cough, and sham controls to test stimulus-selective braking alongside conditioned streaming target-speaker frontends or larger-scale native speaker adaptation.

\paragraph*{Acknowledgments.}
AI-assisted tools were used during the preparation of this work; the author takes full responsibility for the content.

\bibliographystyle{plainnat}
\bibliography{references}

@article{ruabench2026,
  title   = {{RUABench}: A Real-Time Dynamic Manipulation Benchmark for Robot-Use Agents},
  author  = {{RUABench Team} and Zhang, Yixian and Wang, Peihong and Liu, Shengbang and Ye, Shengjie and Liu, Xingyu and Zhang, Huanming and Miao, Yuzhuo and Wei, Mingjie and Yu, Le and Ge, Chang and Yu, Haoyang and Zhu, Weiwen and He, Zhiyi and Du, Zhengye and Li, Tianlin and Chen, Yufan and Zhou, Bencheng and Long, Lingkun and Xiao, Yihan and Wang, Tianyi and Zhou, Zhenyuan and Zuo, Maocheng and Zhu, Yutong and Tang, Wenhao and Huang, Xudong and Zeng, Qixin and Zhang, Quanlu and Zhou, Ao and Ye, Yang and Long, Xiao-Xiao and Yue, Lijun and Zhang, Weinan and Li, Guanbin and Yue, Yufeng and Yang, Yaodong and Li, Lun and Li, Hongyang and Zhang, Kaifeng and Yang, Jianfei and Shao, Lin and Lin, Liang and Yang, Jianlei and Li, Boxun and Wang, Yu and Ding, Wenbo and Gao, Feng and Yu, Chao},
  journal = {arXiv preprint arXiv:2612.25287},
  year    = {2026}
}

@article{vlalagbench2026,
  title   = {{VLALagBench}: Understanding When and Why {VLA} Inference Latency Matters},
  author  = {Wen, Qi and Xu, Borui and Amro, Hussein and Tan, Hongshi and Lin, Hanmin and Ruan, Chaoyi and Liu, Shanghao and Yang, Gang and Liu, Yuejiang and Duan, Jiafei and He, Bingsheng and Clemons, Jason and Kozyrakis, Christos and Jiang, Wenqi},
  journal = {arXiv preprint arXiv:2611.03103},
  year    = {2026}
}

@article{await2026,
  title   = {Action Windows Are Inherently Temporal: A Benchmark for Time-Sensitive Robotic Manipulation},
  author  = {Zhan, Haoxiang and Hong, Haoqin and Zhu, Congcong and Chen, Jingrun},
  journal = {arXiv preprint arXiv:2611.29558},
  year    = {2026}
}

@article{streamrua2026,
  title   = {{StreamRUA}: Full-Duplex Streaming Robot-Use Agents},
  author  = {Yao, Lin},
  journal = {arXiv preprint arXiv:2612.26902},
  year    = {2026}
}

@article{flashrua2026,
  title   = {{FlashRUA}: Slow-Early, Fast-Late Robot-Use Agents via Amortized Action Queues, Quick Preemption, and Queue-Level {RL}},
  author  = {Yao, Lin},
  journal = {arXiv preprint arXiv:2612.13580},
  year    = {2026}
}

@article{ellsa2025,
  title   = {End-to-end Listen, Look, Speak and Act},
  author  = {Wang, Siyin and Yu, Wenyi and Chen, Xianzhao and Tian, Xiaohai and Zhang, Jun and Lu, Lu and Zhang, Chao},
  journal = {arXiv preprint arXiv:2510.16756},
  year    = {2025}
}

@article{ellsabench2026,
  title   = {{ELLSA-Bench}: Towards Omnimodal Benchmarking of Closed-Loop Human-Scene-Robot Interaction},
  author  = {Zhang, Renrui and Wang, Siyin and Ding, Lei and Hou, Siyuan and Wang, Jun and Zhang, Chao},
  journal = {arXiv preprint arXiv:2612.11226},
  year    = {2026}
}

@article{rtc2025,
  title   = {Real-Time Execution of Action Chunking Flow Policies},
  author  = {Black, Kevin and Galliker, Manuel Y. and Levine, Sergey},
  journal = {arXiv preprint arXiv:2506.07339},
  year    = {2025}
}

@article{ttrtc2025,
  title   = {Training-Time Action Conditioning for Efficient Real-Time Chunking},
  author  = {Black, Kevin and Ren, Allen Z. and Equi, Michael and Levine, Sergey},
  journal = {arXiv preprint arXiv:2512.05964},
  year    = {2025}
}

@article{vlash2025,
  title   = {{VLASH}: Real-Time {VLAs} via Future-State-Aware Asynchronous Inference},
  author  = {Tang, Jiaming and Sun, Yufei and Zhao, Yilong and Yang, Shang and Lin, Yujun and Zhang, Zhuoyang and Hou, James and Lu, Yao and Liu, Zhijian and Han, Song},
  journal = {arXiv preprint arXiv:2512.01031},
  year    = {2025}
}

@article{asyncvla2025,
  title   = {{AsyncVLA}: Asynchronous Flow Matching for Vision-Language-Action Models},
  author  = {Jiang, Yuhua and Cheng, Shuang and Ding, Yan and Gao, Feifei and Qi, Biqing},
  journal = {arXiv preprint arXiv:2511.14148},
  year    = {2025}
}

@article{vlas2025,
  title   = {{VLAS}: Vision-Language-Action Model With Speech Instructions For Customized Robot Manipulation},
  author  = {Zhao, Wei and Ding, Pengxiang and Zhang, Min and Gong, Zhefei and Bai, Shuanghao and Zhao, Han and Wang, Donglin},
  journal = {arXiv preprint arXiv:2502.13508},
  year    = {2025}
}

@article{roboomni2025,
  title   = {{RoboOmni}: Proactive Robot Manipulation in Omni-modal Context},
  author  = {Wang, Siyin and Fu, Jinlan and Liu, Feihong and He, Xinzhe and Wu, Huangxuan and Shi, Junhao and Huang, Kexin and Fei, Zhaoye and Gong, Jingjing and Wu, Zuxuan and Jiang, Yu-Gang and Ng, See-Kiong and Chua, Tat-Seng and Qiu, Xipeng},
  journal = {arXiv preprint arXiv:2510.23763},
  year    = {2025}
}

@article{hear2026,
  title   = {Towards the Vision-Sound-Language-Action Paradigm: The {HEAR} Framework for Sound-Centric Manipulation},
  author  = {Nie, Chang and Deng, Tianchen and Wang, Guangming and Liu, Zhe and Wang, Hesheng},
  journal = {arXiv preprint arXiv:2603.16086},
  year    = {2026}
}

@article{socialvla2026,
  title   = {{SocialVLA}: A Social Perception Gateway for Human-Reaction-Based Failure Detection and Recovery in {VLA} Manipulation},
  author  = {Konstantinova, Sofya and Cabrera, Miguel Altamirano and Lykov, Artem and Tsetserukou, Dzmitry},
  journal = {arXiv preprint arXiv:2610.02360},
  year    = {2026}
}

@article{speechpi05_2026,
  title   = {Late Breaking Results: Audio-Language-Action Models with Direct Speech Conditioning for Robotic Manipulation},
  author  = {Nan, Enfu and Zhao, Pu and Chen, Yixiao and Zhao, Lin and Lin, Juyi and Wang, Chen and Chen, Weiwei and Wang, Yanzhi},
  journal = {arXiv preprint arXiv:2610.33866},
  year    = {2026}
}

@article{activelistening2026,
  title   = {Active Listening: Learning to Move for Embodied Target Speech Extraction},
  author  = {Qian, Yuanhang and Pei, Hanchen and Zhang, Hao and Huang, Gongping},
  journal = {arXiv preprint arXiv:2612.18140},
  year    = {2026}
}

@article{cocktailasr2026,
  title   = {{Xiaomi-CocktailASR-1} Technical Report},
  author  = {Zhang, Yiru and Su, Hang and Fan, Lichun and Zeng, Ying and Liu, Chang and Wang, Yifeng and Liang, Yuquan and Li, Tao and Li, Lian and Yang, Wenhao and Luan, Jian and Zou, Cong and Qu, Heng},
  journal = {arXiv preprint arXiv:2609.11274},
  year    = {2026}
}

@article{thinkingcocktail2025,
  title   = {Thinking in cocktail party: {Chain-of-Thought} and reinforcement learning for target speaker automatic speech recognition},
  author  = {Zhang, Yiru and Su, Hang and Fan, Lichun and Luo, Zhenbo and Luan, Jian},
  journal = {arXiv preprint arXiv:2509.15612},
  year    = {2025}
}

@article{musi2026,
  title   = {Can Large Audio Language Models Ignore Multilingual Distractors? An Evaluation of Their Selective Auditory Attention Capabilities},
  author  = {Koo, Heejoon},
  journal = {arXiv preprint arXiv:2605.17225},
  year    = {2026}
}

@article{latte2026,
  title   = {Phonology-Aware Speaker Extraction Frontend for Audio {LLMs}},
  author  = {Chen, Yanxiang and Deng, Haoyuan and Wang, Jinyu and Chen, Hongyi and Li, Dingshan and Huang, Runlin and Su, Weifeng},
  journal = {arXiv preprint arXiv:2610.13500},
  year    = {2026}
}

@article{listenthenresynth2026,
  title   = {Listen, Then Resynthesize: Streaming Target Speaker Extraction with Target-Aware Semantic Conditioning},
  author  = {Li, Xu and Zhang, Yanglin and Yu, Mingdong and Wu, Zhizheng},
  journal = {arXiv preprint arXiv:2612.05293},
  year    = {2026}
}

@article{falcon2026,
  title   = {Efficient Streaming Audio-Visual Target Speaker Extraction for Real-World Acoustic Scenes},
  author  = {Sang, Wendi and Li, Kai and Li, Yifan and Huang, Jianqiang and Hu, Xiaolin},
  journal = {arXiv preprint arXiv:2610.32749},
  year    = {2026}
}

@article{afwtse2026,
  title   = {Beyond the Stability--Plasticity Frontier in Streaming Target Speaker Extraction},
  author  = {Ma, Yuesheng and He, Linyang and Mesgarani, Nima},
  journal = {arXiv preprint arXiv:2609.20463},
  year    = {2026}
}

@article{avste2026,
  title   = {Noise Adaptive Streaming Audio-Visual Speech Token Enhancement for Robust Full-Duplex Spoken Dialogue Models},
  author  = {Godiva, Bella and Kim, Yeonju and Ro, Yong Man},
  journal = {arXiv preprint arXiv:2609.08390},
  year    = {2026}
}

@article{emip2026,
  title   = {{EMIP}: Embodied Multi-Party Interaction Platform},
  author  = {Terao, Koichiro and Sagara, Rikunari and Nagao, Moe and Iwahashi, Naoto},
  journal = {arXiv preprint arXiv:2611.29333},
  year    = {2026}
}

@article{a2r2026,
  title   = {{HEAR} Who Said What: Unlocking Speaker-Attributed Reasoning via Counterfactual Voice Grounding},
  author  = {Lee, Dongwook and Park, Sangkwon and Song, Eunwoo and Lee, Che Hyun and Cho, Youngho and Kim, Junho and Yi, June Young and Kim, Heeseung and Yoon, Sungroh},
  journal = {arXiv preprint arXiv:2608.29120},
  year    = {2026}
}

@article{tsencoder2026,
  title   = {{TS-Encoder}: {Target-Speaker}-Aware Speech Encoding for Speech {LLMs} in Overlapping Speech},
  author  = {Li, Duojia and Wang, Shuai and Zhang, Ke and Hong, Qingyang and Li, Lin and Li, Haizhou},
  journal = {arXiv preprint arXiv:2612.33382},
  year    = {2026}
}

@article{physiomniduplex2026,
  title   = {{PhysiOmniDuplex-Bench}: A Benchmark for Embodied Interactive Agents in Real-World Physical Environments},
  author  = {Feng, Kang and Wang, Yi and Wang, Jian and Shen, Lin and Liu, Dong and Wang, Weijie and Yuan, Mingcai and Xu, Chang and Wang, Shaobo and Zhang, Huijun and Yang, Shaolei and Qu, Xiaoye and Tu, Zhijun and Wang, Anna and Liu, Shengqiang and {Rachel}},
  journal = {arXiv preprint arXiv:2611.40424},
  year    = {2026}
}

@article{fame2026,
  title   = {Adapting Speech Foundation Models for {Target-Speaker} {ASR} via Prefix-Based Enrollment-Mixture Attention},
  author  = {Wang, Yushi and Rong, Xiaobin and Song, Zeyan and Gao, Jun and Lu, Jing},
  journal = {arXiv preprint arXiv:2612.17066},
  year    = {2026}
}

@article{listenvla2026,
  title   = {Listen Before Act: Audio-Conditioned Robot Manipulation with {ListenVLA}},
  author  = {Fan, Jiaqi and Xu, Rui and Xia, Jiakun and Fan, Xuyu and Ma, Shuailei and Wang, Yuefeng and Wang, Qing and Zhang, Jiarui and Fu, Yili and Li, Xu},
  journal = {arXiv preprint arXiv:2610.16313},
  year    = {2026}
}

@article{avpvqe2026,
  title   = {Adapting Personalized Speech Enhancement for Low-Latency Audio-Visual {Target-Speaker} Extraction},
  author  = {Rashed, Rayhan and Filipi, Senja and Cutler, Ross},
  journal = {arXiv preprint arXiv:2609.30631},
  year    = {2026}
}

@article{tsvap2026,
  title   = {Dialogue-Based Streaming Audio-Visual Target Speaker Extraction with Predictive Dialogue Information},
  author  = {Zhang, Shuhan and Wu, Wenxuan and Li, Haizhou},
  journal = {arXiv preprint arXiv:2609.30774},
  year    = {2026}
}

@article{listenonlytome2022,
  title   = {Listen only to me! How well can target speech extraction handle false alarms?},
  author  = {Delcroix, Marc and Kinoshita, Keisuke and Ochiai, Tsubasa and Zmolikova, Katerina and Sato, Hiroshi and Nakatani, Tomohiro},
  journal = {arXiv preprint arXiv:2204.04811},
  year    = {2022}
}

@article{talk2switch2026,
  title   = {Speak, Plan, Switch: A Benchmark and Interactive Agent Harness for Acting on Evolving User Intent},
  author  = {Fan, Geyi and Wang, Yuji and Su, Yi and Zhang, Tong and Ma, Shilin and Lin, Mu and Zou, Peilang and Tang, Yansong},
  journal = {arXiv preprint arXiv:2612.37610},
  year    = {2026}
}

@article{forceduplex2026,
  title   = {{ForceDuplex}: Full-Duplex Force-Aware Robot Agents that Listen, Feel and Revise While Acting},
  author  = {Sun, Wangyu and Li, Shuai and Zheng, Yuhua and Cang, Naimeng and Wu, Suoquan and Zhao, Yihong},
  journal = {arXiv preprint arXiv:2612.36391},
  year    = {2026}
}

@article{aurchestra2026,
  title   = {Fine-grained Soundscape Control for Augmented Hearing},
  author  = {Oh, Seunghyun and Itani, Malek and Gauri, Aseem and Gollakota, Shyamnath},
  journal = {arXiv preprint arXiv:2603.00395},
  year    = {2026}
}

@article{wavjepa2025,
  title   = {{WavJEPA}: Joint-Embedding Predictive Learning of General-Purpose Audio Representations From Raw Waveforms},
  author  = {Yuksel, Goksenin and Guetschel, Pierre and Tangermann, Michael and van Gerven, Marcel and van der Heijden, Kiki},
  journal = {arXiv preprint arXiv:2509.23238},
  year    = {2025}
}

@misc{dupla2026,
  title        = {{LIBERO-OmniDuplex}: A Full-Duplex Spoken-Instruction Manipulation Benchmark and Dataset ({DUPLA})},
  author       = {{DUPLA Contributors}},
  howpublished = {Hugging Face Datasets (\url{https://huggingface.co/datasets/habaniu/Libero-OmniDuplex}) and GitHub (\url{https://github.com/habaniu/duplex-vla})},
  year         = {2026}
}

@misc{gemma4_2026,
  title        = {Gemma 4 Open-Weight Multimodal Models (\texttt{google/gemma-4-E4B-it})},
  author       = {{Google DeepMind}},
  howpublished = {Hugging Face Model Hub},
  year         = {2026}
}

@inproceedings{desplanques2020ecapa,
  title     = {{ECAPA-TDNN}: Emphasized Channel Attention, Propagation and Aggregation in {TDNN} Based Speaker Verification},
  author    = {Desplanques, Brecht and Thienpondt, Jenthe and Demuynck, Kris},
  booktitle = {Interspeech},
  year      = {2020}
}

@inproceedings{subakan2021sepformer,
  title     = {Attention is All You Need in Speech Separation ({SepFormer})},
  author    = {Subakan, Cem and Ravanelli, Mirco and Cornell, Samuele and Bronzi, Mirko and Zhong, Jianyuan},
  booktitle = {IEEE ICASSP},
  year      = {2021}
}

@inproceedings{maciejewski2020whamr,
  title     = {{WHAMR!}: Noisy and Reverberant Single-Channel Speech Separation},
  author    = {Maciejewski, Matthew and Wichern, Gordon and McQuinn, Emmett and Le Roux, Jonathan},
  booktitle = {IEEE ICASSP},
  year      = {2020}
}

@article{ravanelli2021speechbrain,
  title   = {{SpeechBrain}: A General-Purpose Speech Toolkit},
  author  = {Ravanelli, Mirco and Parcollet, Titouan and Plantinga, Peter and others},
  journal = {arXiv preprint arXiv:2106.04624},
  year    = {2021}
}

@inproceedings{radford2023whisper,
  title     = {Robust Speech Recognition via Large-Scale Weak Supervision},
  author    = {Radford, Alec and Kim, Jong Wook and Xu, Tao and Brockman, Greg and McLeavey, Christine and Sutskever, Ilya},
  booktitle = {ICML},
  year      = {2023}
}

@inproceedings{panayotov2015librispeech,
  title     = {{LibriSpeech}: An {ASR} Corpus Based on Public Domain Audio Books},
  author    = {Panayotov, Vassil and Chen, Guoguo and Povey, Daniel and Khudanpur, Sanjeev},
  booktitle = {IEEE ICASSP},
  year      = {2015}
}

@inproceedings{piczak2015esc50,
  title     = {{ESC}: Dataset for Environmental Sound Classification},
  author    = {Piczak, Karol J.},
  booktitle = {ACM Multimedia},
  year      = {2015}
}

@article{tao2024maniskill3,
  title   = {{ManiSkill3}: {GPU} Parallelized Robotics Simulation and Rendering for Generalizable Embodied {AI}},
  author  = {Tao, Stone and Xiang, Fanbo and Shukla, Arth and Qin, Yuzhe and Hinrichsen, Xander and Yuan, Xiaodi and Bao, Chen and Lin, Xinsong and Liu, Yulin and Chan, Tse-kai and Gao, Yuan and Li, Xuanlin and Mu, Tongzhou and Xiao, Nan and Gurha, Arnav and Huang, Zhiao and Calandra, Roberto and Chen, Rui and Luo, Shan and Su, Hao},
  journal = {arXiv preprint arXiv:2410.00425},
  year    = {2024}
}

@misc{kokoro82m,
  title        = {Kokoro-82M Open-Weight Text-to-Speech},
  author       = {{Hexgrad}},
  howpublished = {Hugging Face Model Hub},
  year         = {2025}
}

% ============================================================================
\clearpage
\appendix

\section{Task Details, Arm Crosswalk, and Positioning Matrix}
\label{app:impl}

\paragraph{Speech Splits, Calibration, and Prerequisite Harness.}
Kokoro-82M ($16\,\text{kHz}$) \citep{kokoro82m} voices and mid-motion intervention templates are strictly disjoint across \texttt{train} ($6$ US voices: \texttt{af\_bella}, \texttt{af\_heart}, \texttt{af\_sarah}, \texttt{am\_adam}, \texttt{am\_echo}, \texttt{am\_michael}; $882$ clips), \texttt{eval} ($4$ unseen voices: \texttt{af\_nicole}, \texttt{bf\_isabella}, \texttt{bm\_george}, \texttt{bm\_lewis}; $132$ clips), and one-shot \texttt{blind\_test} ($4$ voices held out from training and development, $2$ US + $2$ UK: \texttt{af\_sky}, \texttt{am\_fenrir}, \texttt{bf\_alice}, \texttt{bm\_daniel}; $132$ clips); only the pre-episode enrollment prompt (\texttt{"Pick up the \{color\} cube."}) is shared, while \texttt{blind\_test} intervention clips are reused across final evaluation Suites~1 and~3A (at least $12$ shared clip IDs in saved traces, e.g., \texttt{blind\_test\_post\_clap\_switch\_af\_sky\_pc\_bt\_01\_blue} in \texttt{blind\_v5\_ep\_004/076} and \texttt{ood\_ep\_002}).
The measured-delay control loop in Algorithm~1 is implemented in \texttt{src/sim\_skydive/async\_env.py} (lines 1310--1533; Python package namespace \texttt{sim\_skydive}).
The $5\,\text{s}$ causal audio buffer begins at $-1.30\,\text{s}$ and caps available samples at $\min(t_{\text{obs}}, 3.70\,\text{s})$ with zero-padding thereafter; the variable-duration pre-episode enrollment clip is anchored by its end at $-0.15\,\text{s}$ (modular extraction window $[-1.30, -0.05)\,\text{s}$).
Train-only calibration (\texttt{b582287}, SHA256 \texttt{ac2182929b8da5c28cd58b12a78099eeecb7e764c31448c2605f1a33ce1954fa}) selected \texttt{ecapa\_raw} (AUROC $0.9749$, balanced accuracy $0.9267$, $\tau_{\text{sv}}=0.212496$) over \texttt{ecapa\_asnorm} ($0.9017$), \texttt{wavlm\_raw} ($0.7830$, $71.4\%$ same-gender FPR), and \texttt{wavlm\_asnorm} ($0.7767$), with $\tau_{\text{ov}}=0.344714$ (AUROC $0.9367$), $\tau_{\text{sv\_sep}}=0.120234$ (train channel/prefix FPR $24/175$), $\tau_{\text{sv\_sep\_fallback}}=0.217901$ ($0\%$ train FPR), and \texttt{DoubleClap} (\texttt{prominence}=\texttt{height}=$0.16055$, \texttt{max\_low\_freq\_ratio}=$0.15636$; train TPR $39/40$, speech FPR $0/84$).
Prior to formal audio experiments, \texttt{verdicts/harness.json} (\texttt{mode=new\_benchmark}, \texttt{eval\_mode=trained}, \texttt{covers\_training\_loop=true}, commit \texttt{c0202bf}) passed \texttt{verdict\_check.py {-}{-}harness}, reproducing baseline ordering on static grasp (\texttt{oracle\_async\_3hz\_static} $=1.00$, \texttt{gemma4\_sync\_sft\_static} $=1.00$, \texttt{gemma4\_zero\_shot\_static} $=0.00$) and dynamic moving targets ($0.95 > 0.025 > 0.00$) plus a $1.00 \to 0.00$ degradation drop under shuffled-action SFT.

\paragraph{Arm Identifier Crosswalk.}
Reader-facing arm names map one-to-one to repository identifiers:
\texttt{SFT-V2} $\leftrightarrow$ \texttt{gemma4\_av\_v4\_sft};
\texttt{GRPO-V4} $\leftrightarrow$ \texttt{gemma4\_av\_v4\_grpo};
\texttt{MOD-CAS} $\leftrightarrow$ \texttt{gemma4\_modular\_av\_cascade\_v2\_grpo};
\texttt{MOD-SEP} $\leftrightarrow$ \texttt{gemma4\_modular\_sep\_av\_cascade\_grpo};
\texttt{MOD-SEP-FB} $\leftrightarrow$ \texttt{gemma4\_modular\_sep\_fallback\_av\_cascade\_grpo};
\texttt{MOD-SEP-ORC} $\leftrightarrow$ \texttt{gemma4\_modular\_sep\_oracle\_grpo}.
In Appendix~\ref{app:dev}, \texttt{MOD-CAS (fixed)} and \texttt{MOD-ORC (parse)} denote the pre-Path-2 \texttt{WavLM-SV} arms \texttt{gemma4\_modular\_av\_cascade\_grpo} and \texttt{gemma4\_modular\_av\_cascade\_oracle\_parse\_grpo}.

\subsection{Related-Work Positioning Matrix}
\label{app:matrix}

Table~\ref{tab:positioning} positions MidMotion against inspected robotics and selective-hearing benchmarks using their documented profiles (\texttt{N/A} = outside the documented scope/profile; \texttt{NR} = not reported in the inspected source; pinpoint section/table/config locators are listed where directly verified, while paper-level arXiv scope is indicated otherwise).
Performance numbers across distinct tasks and embodiments are intentionally omitted.

\begin{table}[htbp]
  \centering
  \caption{\textbf{Appendix A.1 positioning matrix.} Control-level scope, latency coupling, multi-speaker intervention, counterfactual design, and non-speech impulse controls across documented benchmark profiles (\texttt{N/A} = outside documented scope/profile; \texttt{NR} = not reported in inspected source; RUABench, VLALagBench, and AWAIT are non-audio manipulation benchmarks; DUPLA \texttt{prof.\_v1} denotes \texttt{eval\_profile\_v1.yaml}).}
  \label{tab:positioning}
  \scriptsize
  \setlength{\tabcolsep}{1.8pt}
  \begin{tabular}{@{}llllll@{}}
    \toprule
    Work / Locator & Control level & Latency model & Multi-spk. & Counterfactual & Non-speech \\
    \midrule
    RUABench \citep{ruabench2026} (paper-level) & Manip.\ loop & Charged real-time & N/A & N/A & N/A \\
    VLALagBench \citep{vlalagbench2026} (paper-level) & VLA loop & Charged/inj.\ lag & N/A & N/A & N/A \\
    AWAIT \citep{await2026} (paper-level) & Time-sens.\ manip. & Deadline window & N/A & N/A & N/A \\
    ELLSA-Bench \citep{ellsabench2026} (\S 5, G.1) & $1\,\text{Hz}$ meta-act. & Sim barrier (G.1) & N/A (1-usr) & N/A & N/A \\
    DUPLA \citep{dupla2026} (README, \texttt{prof.\_v1}) & Duplex ($10\,\text{Hz}$ demo) & Frozen (\texttt{prof.\_v1}) & N/A (1-usr) & $2{,}562$ pairs & N/A \\
    ForceDuplex \citep{forceduplex2026} (\S VIII-C, Tab.\ I) & $125\,\text{Hz}$ force & $4\,\text{ms}$ edit-to-0 & NR & N/A & Force (no aud.) \\
    HEAR \citep{hear2026} (\S 6.1.2, 7.5) & Flow manip. & Zero sim (\S 6.1.2) & N/A (\S 7.5) & N/A (resets) & NR (real sp.) \\
    ListenVLA \citep{listenvla2026} (Tab.\ IV) & Audio manip. & NR & N/A & Audio swap (IV) & NR \\
    RoboOmni \citep{roboomni2025} (\S\S 3--5) & Omni manip. & NR & Overlap & N/A & Audio events \\
    PhysiOmniDuplex \citep{physiomniduplex2026} (\S 6.2) & Offline ($130$ recs) & N/A (offline) & Attrib. & N/A & NR (real recs) \\
    A2R \citep{a2r2026} (Tab.\ 1, H) & Offline QA & N/A (offline) & Overlap & Voice-swap & N/A \\
    TS-Encoder \citep{tsencoder2026} (\S VI-C) & Offline LLM & N/A (offline) & Overlap & Enroll ($3\text{k}$) & N/A \\
    \midrule
    \textbf{MidMotion (Ours)} & $50\,\text{Hz}$ / gated & Meas.\ $r_k\!\to\!t_{\text{apply}}$ & $36$ ov.+$18$ sg & Post-onset (off.) & Clap/cough/kn. \\
    \bottomrule
  \end{tabular}
\end{table}

\paragraph{Primary-Source Verification Locators.}
For full audit traceability of the figures and scope claims summarized in Section~\ref{sec:related} and Table~\ref{tab:positioning}, the verified primary-source locators are:
ELLSA-Bench \citep{ellsabench2026} (\S 5, App.~F/G.1);
DUPLA / LIBERO-OmniDuplex \citep{dupla2026} (\texttt{demonstrations/README.md}, \texttt{eval\_profile\_v1.yaml} with \texttt{freeze\_sim\_during\_inference: true});
Talk2Switch \citep{talk2switch2026} (Table~2);
ForceDuplex \citep{forceduplex2026} (\S\S III--IV, VIII-C, Table~I);
RoboOmni \citep{roboomni2025} (\S\S 3--5, Tables~1--2);
HEAR \citep{hear2026} (Table~2, \S 6.1.2, \S 6.3, \S 7.5);
ListenVLA \citep{listenvla2026} (Table~IV);
PhysiOmniDuplex-Bench \citep{physiomniduplex2026} (\S 6.2, Table~5, App.~C.3/D.1);
HEAR Who Said What / A2R \citep{a2r2026} (Table~1, \S 3, App.~H);
TS-Encoder \citep{tsencoder2026} (\S VI-C, Table~IV);
and FAME \citep{fame2026} (paper-level, arXiv:2612.17066).

% ============================================================================
\section{Development Chronology (\texttt{DEV\_AV\_V4}, \texttt{DEV\_AV\_V5}, Check~1)}
\label{app:dev}

Table~\ref{tab:dev_v4} records the pre-confirm Milestone~3 kill-switch gate on \texttt{DEV\_AV\_V4} (\texttt{e1c7c29}, $N=80$: $40$ audio barge-in + $40$ visual dynamic episodes; $0/520$ arm-episodes $>500\,\text{ms}$).
GRPO-V4 missed the $+10\,\text{pp}$ MME on equal-task-weighted realtime SR ($81.67\%$ vs.\ MOD-CAS (fixed) $80.83\%$, $+0.83\,\text{pp}$; tied with MOD-ORC (parse) at $81.67\%$), showed a non-significant audio-only T3 gap ($\Delta=+7.50\,\text{pp}$, $95\%$ CI $[-7.67, +22.67]\,\text{pp}$), and trailed SFT-V2 on audio barge-in ($36/40$ vs.\ $38/40$).
Two zero-shot probes exposed complementary failures: native arms collapsed to $1/10$ on overlapping cocktail switches, while MOD-CAS (fixed) collapsed to $2/10$ on same-gender bystanders, where cross-gender-only WavLM calibration was a plausible contributor alongside backend and suite differences.
As development-only latency context, \texttt{e1c7c29} logged $14/20$ positive canary warnings (up to $+30.939\,\text{ms}$, a host-load confound noted in its archived audit).

\begin{table}[htbp]
  \centering
  \caption{\textbf{Pre-confirm P0 kill-switch on \texttt{DEV\_AV\_V4} (commit \texttt{e1c7c29}, \texttt{seed=42}).} Audio barge-in ($/40$) plus same-gender ($/10$) and overlapping cocktail ($/20$, switch $/10$) probes. Pre-Path-2 modular arms used cross-gender-only WavLM calibration.}
  \label{tab:dev_v4}
  \begingroup\small\setlength{\tabcolsep}{3pt}
\begin{tabular}{@{}lrrrrrrr@{}}
\toprule
Arm & Static /20 & T3 /40 & Strict /40 & Same /10 & Mix /20 & Switch /10 & ms (p50) \\
\midrule
SFT-V2 & 20 & 38 & 37 & 8 & 11 & 1 & 205.8 \\
GRPO-V4 & 20 & 36 & 35 & 8 & 11 & 1 & 215.6 \\
MOD-CAS (fixed) & 20 & 33 & 31 & 2 & 15 & 6 & 181.8 \\
MOD-ORC (parse) & 20 & 34 & 34 & 0 & 15 & 5 & 163.5 \\
\bottomrule
\end{tabular}
\endgroup

\end{table}

After isolating an own-bug Stage~1 R1 run (\texttt{m4\_stage1\_c69225b/INVALIDATED.json}), clean Stage~1 R2 (\texttt{6ebab1d}) evaluated \texttt{DEV\_AV\_V5} ($N=108$; $0$ ticks $>500\,\text{ms}$, $4$ ticks $>350\,\text{ms}$, max $364.59\,\text{ms}$).
Replacing cross-gender WavLM with all-gender ECAPA under the expanded \texttt{DEV\_AV\_V5} suite and calibration coincided with MOD-CAS reaching $18/18$ same-gender rejection and $87/108$ ($80.56\%$) overall strict SR (noting suite and calibration both changed); MOD-SEP reached $93/108$ ($86.11\%$, strict error rate $13.89\%$, one-sided $95\%$ upper bound $19.44\%$), yielding pre-registered verdict \texttt{INCONCLUSIVE / HOLD} in \texttt{verdicts/path2\_stage1.json}.
Follow-up Check~1 (\texttt{b582287}) ran MOD-SEP-FB as a single-arm follow-up on \texttt{DEV\_AV\_V5} (not a $6$-arm interleaved comparison, with one $+13.850\,\text{ms}$ canary warning and $0$ ticks $>350\,\text{ms}$), reaching $95/108$ (cocktail switch $10/18$), still below MOD-SEP-ORC ($102/108$, cocktail switch $17/18$).
Check~2 R2 (\texttt{77578f4}) then halted Stage~2 closed-loop RL (\texttt{verdicts/path2\_optionA\_result.json}: \texttt{CHECK1\_PASS / CHECK2\_FAIL / HALT\_AND\_PIVOT\_OPTION\_B}), leading to the frozen one-shot Milestone~5A evaluation (\texttt{df10098} / \texttt{4b9fbdf}).

% ============================================================================
\section{Complete Blind Results, Deadlines, Failure Taxonomy, and Telemetry}
\label{app:blind_full}

\begin{figure}[htbp]
  \centering
  \includegraphics[width=\textwidth]{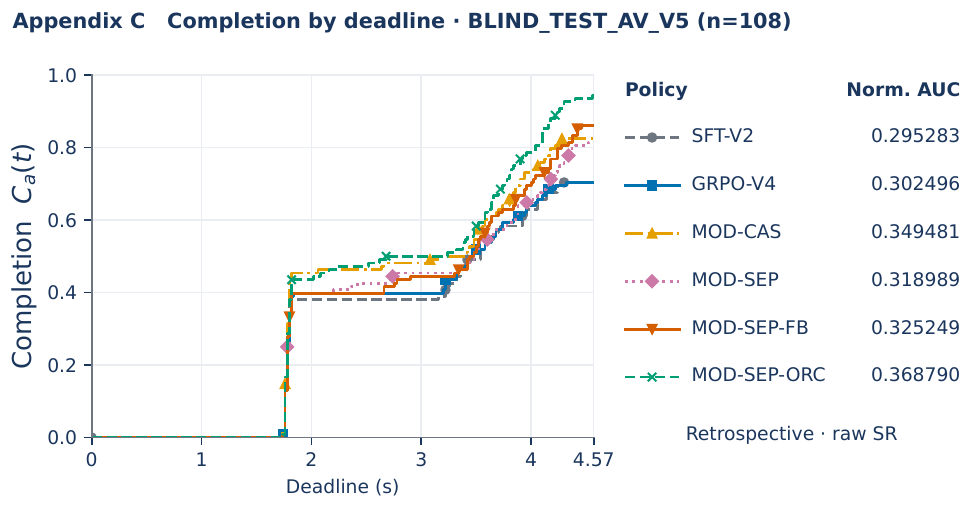}
  \caption{\textbf{Raw-SR completion curves $C_a(t)$ on \texttt{BLIND\_TEST\_AV\_V5} ($N=108$, retrospective exploratory).} Curves use raw success ($H_{ia}$) with nominal horizon $T=4.57\,\text{s}$ (failures assigned $T$). Legend reports exact normalized $\mathrm{AUC}_a = 1 - \mathrm{mean}(T_{\text{eff}})/T$.}
  \label{fig:deadlines}
\end{figure}

Table~\ref{tab:v5_blind} reports the complete $6$-arm $\times$ $6$-subtype strict-SR matrix and pooled-call latency quantiles on \texttt{BLIND\_TEST\_AV\_V5}, alongside the five available \texttt{DEV\_AV\_V5} aggregate totals (SFT-V2 did not run a full $108$-episode \texttt{DEV\_AV\_V5} evaluation---excluding its $12$-episode Phase-0 non-blind smoke, where it scored $10/12$---and is marked ---).
Figure~\ref{fig:deadlines} plots the retrospective raw-SR completion curves $C_a(t)$ (Eq.~\eqref{eq:auc}) over $N=108$ blind episodes using raw success $H_{ia}$ (which exceeds strict SR by $1$ on MOD-CAS, MOD-SEP-FB, and MOD-SEP-ORC due to \texttt{blind\_v5\_ep\_089}).
Table~\ref{tab:app_c} details exact raw/strict outcomes, completions by $3.0\,\text{s}$, normalized AUC, strict failure taxonomy, and per-call inference latency quantiles from all $108$ blind episodes in the raw shard bundles.

\begin{table}[htbp]
  \centering
  \caption{\textbf{Complete \texttt{BLIND\_TEST\_AV\_V5} ($N=108$) strict-SR matrix and available \texttt{DEV\_AV\_V5} aggregate totals.} Retrospective task-exposure groupings \texttt{ID} ($/54$: Clean+Clap+Benign) and \texttt{OOD} ($/54$: Same+Sw.+Ign.) reflect native V4 training exposure (all $4$ blind voices are unseen in both halves; latency columns report BLIND pooled-call \texttt{p50/max}). \texttt{STATIC\_BLIND} $=20/20$ across all six arms ($0/768$ Suite~1 arm-episodes $>350\,\text{ms}$).}
  \label{tab:v5_blind}
  \begingroup\small\setlength{\tabcolsep}{3pt}
\begin{tabular}{@{}lrrrrrrrrrrr@{}}
\toprule
Arm & Dev & Blind & ID & OOD & Clean & Clap & Benign & Same & Sw. & Ign. & p50/max \\
Strict SR & /108 & /108 & /54 & /54 & /18 & /18 & /18 & /18 & /18 & /18 & ms \\
\midrule
SFT-V2 & --- & 76 & 53 & 23 & 17 & 18 & 18 & 5 & 0 & 18 & 159/285 \\
GRPO-V4 & 82 & 76 & 51 & 25 & 16 & 17 & 18 & 7 & 0 & 18 & 161/278 \\
MOD-CAS & 87 & 88 & 50 & 38 & 17 & 16 & 17 & 18 & 2 & 18 & 123/258 \\
MOD-SEP & 93 & 88 & 47 & 41 & 13 & 16 & 18 & 14 & 9 & 18 & 131/289 \\
MOD-SEP-FB & 95 & 92 & 48 & 44 & 15 & 16 & 17 & 15 & 12 & 17 & 131/316 \\
MOD-SEP-ORC & 102 & 101 & 48 & 53 & 16 & 15 & 17 & 18 & 17 & 18 & 115/261 \\
\bottomrule
\end{tabular}
\endgroup

\end{table}

\begin{table}[htbp]
  \centering
  \caption{\textbf{Suite~1 blind completion, strict failure taxonomy, and per-call inference latency quantiles (retrospective exploratory, $N=108$).} Latency quantiles are computed directly over all recorded \texttt{dt\_infer\_ms\_list} calls without summing component medians.}
  \label{tab:app_c}
  \footnotesize
  \setlength{\tabcolsep}{3.2pt}
  \begin{tabular}{@{}lrrrrrrrrrrr@{}}
    \toprule
    Arm & Raw & $C(3\text{s})$ & AUC & Init.\ & Byst.\ & Time. & Ben.\ & Calls & $p_{50}$ & $p_{95}$ & Max \\
    & $/108$ & $/108$ & & fail & fail & fail & pen. & $n$ & (ms) & (ms) & (ms) \\
    \midrule
    SFT-V2 & $76$ & $41$ & $0.295283$ & $18$ & $13$ & $1$ & $0$ & $1{,}250$ & $159.2$ & $230.8$ & $284.9$ \\
    GRPO-V4 & $76$ & $43$ & $0.302496$ & $19$ & $11$ & $2$ & $0$ & $1{,}231$ & $160.6$ & $234.9$ & $277.8$ \\
    MOD-CAS & $89$ & $52$ & $0.349481$ & $14$ & $3$ & $2$ & $1$ & $1{,}875$ & $123.3$ & $226.1$ & $257.5$ \\
    MOD-SEP & $88$ & $49$ & $0.318989$ & $11$ & $5$ & $4$ & $0$ & $1{,}898$ & $131.1$ & $226.0$ & $289.1$ \\
    MOD-SEP-FB & $93$ & $48$ & $0.325249$ & $5$ & $6$ & $4$ & $1$ & $1{,}988$ & $130.7$ & $224.6$ & $316.2$ \\
    MOD-SEP-ORC & $102$ & $54$ & $0.368790$ & $4$ & $0$ & $2$ & $1$ & $2{,}048$ & $115.2$ & $221.9$ & $261.3$ \\
    \bottomrule
  \end{tabular}
\end{table}

\begin{table}[htbp]
  \centering
  \caption{\textbf{Joint three-arm strict-SR partition over GRPO-V4 ($G$), MOD-CAS ($C$), and MOD-SEP-FB ($F$) on \texttt{BLIND\_TEST\_AV\_V5} ($N=108$, retrospective exploratory).} Sums recover $G=76/108$, $C=88/108$, $F=92/108$; $F$ vs.\ $G$ is $23$ wins / $7$ losses (net $+16$) and $F$ vs.\ $C$ is $11$ wins / $7$ losses (net $+4$).}
  \label{tab:joint_gcf}
  \footnotesize
  \setlength{\tabcolsep}{4.5pt}
  \begin{tabular}{@{}lcccrl@{}}
    \toprule
    Pattern $(G,C,F)$ & $G$ & $C$ & $F$ & Count & Role in paired contrasts \\
    \midrule
    $(0,0,0)$ & Fail & Fail & Fail & $6$ & Tie ($G=C=F=0$) \\
    $(0,0,1)$ & Fail & Fail & Pass & $10$ & $F$ beats $G$ and $C$ (all $10$ in \texttt{cocktail\_operator\_switch}) \\
    $(0,1,0)$ & Fail & Pass & Fail & $3$ & $F$ loses to $C$ (tie vs.\ $G$) \\
    $(0,1,1)$ & Fail & Pass & Pass & $13$ & $F$ beats $G$; unseparated $C$ also succeeds \\
    $(1,0,0)$ & Pass & Fail & Fail & $3$ & $F$ loses to $G$ (tie vs.\ $C$) \\
    $(1,0,1)$ & Pass & Fail & Pass & $1$ & $F$ beats $C$ (double clap; tie vs.\ $G$) \\
    $(1,1,0)$ & Pass & Pass & Fail & $4$ & $F$ loses to both $G$ and $C$ \\
    $(1,1,1)$ & Pass & Pass & Pass & $68$ & Tie ($G=C=F=1$) \\
    \midrule
    \textbf{Total} & $76$ & $88$ & $92$ & $108$ & $F{-}G$: $23/7$ ($+16$); $F{-}C$: $11/7$ ($+4$) \\
    \bottomrule
  \end{tabular}
\end{table}

\paragraph{MOD-SEP-FB Routing Telemetry and Trace Timing Manifest (Retrospective Exploratory).}
Across all $108$ blind episodes in the raw shard bundles, MOD-SEP-FB executed $648$ eligible overlap-gate calls (distinct from the coincidentally equal $648$ blind arm-episodes across $6$ arms): the overlap gate triggered on $369/648$ eligible calls across $67/108$ episodes, and SV-miss fallback triggered $94$ times across $40/108$ episodes.
For our case-level timing manifest (\texttt{generated\_tables.json["exploratory\_case\_timing\_manifest"]}), $78$ episode-arm entries across all $13$ cited episodes comprise $43$ entries with saved full event traces ($t_{\text{obs}}$, $r_k$ from \texttt{worker\_launch.t\_apply\_s}, physical $t_{\text{apply}}$ from \texttt{worker\_apply.t\_s}/\texttt{realtime\_audio\_cmd.t\_s}; containing $25$ unapplied launches across those $43$ traces, while all $328$ saved traces across Suites~1 and~3A contain $266$ more launches than applications) and $35$ summary-only entries (saved selectively on successful runs, reporting only directly logged summary latencies with unavailable event fields set to \texttt{null}).
In native \texttt{GO(x,y,z)} traces (e.g., GRPO-V4 on \texttt{ood\_ep\_002}), the commanded $3\text{D}$ coordinates determine the physical target destination (\texttt{target\_xyz = [0.105, 0.035, 0.02]} adjacent to the blue cube at \texttt{[0.1024, 0.0361, 0.02]}), whereas the logged \texttt{target\_color} metadata field can retain the original target color label (\texttt{red}).
For the two gate-mistriggering cases cited in Section~\ref{sec:closed_loop}, MOD-SEP-FB on non-overlapping same-gender bystander \texttt{blind\_v5\_ep\_013} launches a pause at $t_{\text{obs}}=1.06\,\text{s}$ (applied $1.20\,\text{s}$) before bystander hijacking to red at $2.12\,\text{s}$, whereas on cocktail switch \texttt{blind\_v5\_ep\_014} it pauses at $t_{\text{obs}}=1.00\,\text{s}$ (applied $1.14\,\text{s}$) before raw routing bypasses separated streams and applies the bystander's blue target at $2.16\,\text{s}$.

% ============================================================================
\section{Stage~1.5 Counterfactual Twin Stratifications}
\label{app:twins}

Table~\ref{tab:twin_strata} fulfills all pre-registered \texttt{BLIND\_TEST} stratifications for Probe~A and Probe~B (recomputed directly from raw per-item JSONLs, D3), explicitly distinguishing pair-level SNR (\texttt{pair\_snr\_db}) from operator-relative item SNR (\texttt{item\_op\_snr\_db}, which flips sign across Twin~2) and anchoring accent comparisons within \texttt{gender\_pair=cross}.
As a retrospective exploratory cross-probe check on aligned BLIND pairs, Probe~A vs.\ Probe~B agreement is $23$ both exact, $37$ B-only, $12$ A-only, and $108$ neither.

\begin{table}[htbp]
  \centering
  \caption{\textbf{Registered \texttt{BLIND\_TEST} Stage~1.5 stratifications (recomputed from raw JSONLs).} Canonical descending $+3 / 0 / -3\,\text{dB}$ SNR order. Cross-US and Cross-UK each contain $n=1$ unique blind voice pair ($27$ pairs); Cross-Mixed and Same-Mixed each contain $n=2$ unordered pairs.}
  \label{tab:twin_strata}
  \footnotesize
  \setlength{\tabcolsep}{4pt}
  \begin{tabular}{@{}llrr@{}}
    \toprule
    Dimension & Cell (unit / denominator) & Probe~A & Probe~B \\
    \midrule
    Gender $\times$ Accent & Cross, both UK ($n=1$ voice pair, $/27$ pairs) & $15/27$ & $17/27$ \\
    Gender $\times$ Accent & Cross, both US ($n=1$ voice pair, $/27$ pairs) & $1/27$ & $2/27$ \\
    Gender $\times$ Accent & Cross, mixed US/UK ($n=2$ pairs, $/36$ pairs) & $8/36$ & $18/36$ \\
    Gender $\times$ Accent & Same, mixed US/UK ($n=2$ pairs, $/90$ pairs) & $11/90$ & $23/90$ \\
    \midrule
    Pair SNR (\texttt{pair\_snr\_db}) & $+3$ / $0$ / $-3\,\text{dB}$ ($/60$ pairs each) & $15$ / $9$ / $11$ & $17$ / $22$ / $21$ \\
    Item SNR (\texttt{item\_op\_snr\_db}) & $+3$ / $0$ / $-3\,\text{dB}$ ($/120$ items each) & $80$ / $61$ / $58$ & $88$ / $81$ / $59$ \\
    Pair onset (\texttt{pair\_onset}) & $-0.20$ / $0.00$ / $+0.20\,\text{s}$ ($/60$ pairs each) & $12$ / $11$ / $12$ & $22$ / $20$ / $18$ \\
    Item onset (\texttt{item\_op\_onset}) & $-0.20$ / $0.00$ / $+0.20\,\text{s}$ ($/120$ items each) & $78$ / $66$ / $55$ & $89$ / $76$ / $63$ \\
    Twin type & \texttt{dual\_switch} / \texttt{switch\_vs\_confirm} ($/90$ pairs) & $20$ / $15$ & $31$ / $29$ \\
    \bottomrule
  \end{tabular}
\end{table}

% ============================================================================
\section{Suite~3A Detector Execution Audit and Suite~3B Offline Transfer}
\label{app:real_audio}

\paragraph{Suite~3A Anti-Pooling Exclusions and Subtest~1 Router Telemetry.}
No pooled Suite~3A composite score is reported or used in analysis: the shard merger nulls \texttt{overall\_sr}, \texttt{equal\_task\_weighted\_sr}, \texttt{t3\_sr}, and \texttt{t3\_strict\_sr}, while all other retained legacy aggregate containers in the frozen summary JSON (\texttt{per\_task\_sr}, \texttt{paired\_comparisons}, and per-arm aggregates) are excluded from every table, figure, and inference.
On Subtest~1 (Zero-TTS prose bystander ignore, $n=18$), \texttt{eval\_closed\_loop.py} evaluates any branch-specific \texttt{sv\_is\_operator} acceptance across ticks (using $\tau_{\text{sv\_sep}}=0.120234$ or $\tau_{\text{sv\_sep\_fallback}}=0.217901$ on separated paths rather than the brief's literal fixed $\tau_{\text{sv}}=0.212496$ predicate).
Under this executed router metric: MOD-CAS and MOD-SEP-ORC record $17/18$ ($94.4\%$) SV rejection ($1$ acceptance / $1$ hijack each); MOD-SEP records $16/18$ ($88.9\%$) SV rejection ($1$ hijack plus $1$ \texttt{CONTINUE}-only episode, \texttt{ood\_ep\_024}, whose accepted separated scores $0.1994, 0.1839, 0.1877$ fall below raw $\tau_{\text{sv}}$); and MOD-SEP-FB records $14/18$ ($77.8\%$) SV rejection across $4$ acceptances---two hijacks (\texttt{ood\_ep\_015}, raw SV pause $1.00\,\text{s}$ and blue override $1.48\,\text{s}$; \texttt{ood\_ep\_033}, fallback blue override $1.80\,\text{s}$ without pause), one \texttt{CONTINUE}-only episode (\texttt{ood\_ep\_024}, separated scores $0.1544, 0.1877$), and one empty-ASR outcome (\texttt{ood\_ep\_006}, fallback score $0.2702$, no \texttt{TextIntent}).
Under a sensitivity check over logged scores at fixed $\tau_{\text{sv}}=0.212496$, $17/18$ (MOD-SEP) and $15/18$ (MOD-SEP-FB) episodes have no qualifying score and $0$ qualify as \texttt{CONTINUE}-only (sensitivity only, as unlogged raw-stream scores cannot be reconstructed).

\paragraph{Clap-Detector Execution Denominator and Stimulus Composition.}
Table~\ref{tab:d1_clap} reconciles all $147$ modular telemetry rows logged across the $9$ composed real ESC-50 double-clap episodes in \texttt{suite3a\_sh\{0,1\}/raw\_episode\_shard\_bundle.json}.
Because \texttt{gemma\_policy.py} disables clap scanning while paused (or post-switch/post-confirm), $9$ rows have \texttt{dt\_clap\_ms} $= 0$ (all $9/9$ verified \texttt{servo\_phase=PAUSED}: $2$ in \texttt{ood\_ep\_032} for MOD-SEP-FB and $7$ in \texttt{ood\_ep\_050} for MOD-SEP-ORC), leaving $138$ timed detector calls across the four arms sharing the identical detector and input episodes ($0/9$ detected episodes per arm; $0/138$ timed calls).
The executed model-blind transient extraction procedure (\texttt{src/sim\_skydive/real\_human\_ood.py}; procedural differences from the brief documented in Appendix~\ref{app:repro}) yielded $5$ unique isolated ESC-50 claps across $3$ clips / $2$ Freesound recordings (\texttt{3-197435-A/B-22}, \texttt{2-76408-C-22}), reused across the $9$ positive and $3$ negative single-clap episodes.
In \texttt{compose\_real\_double\_clap\_waveform}, each double-clap preamble prepends a $0.02\,\text{s}$ onset pad before the first $0.15\,\text{s}$ clap crop (\texttt{tot\_dur = 0.02 + inter\_clap\_s + 0.15}, followed by $0.55\,\text{s}$ silence before scheduled post-clap WAV placement), so all $9$ sampled inter-clap intervals lie strictly inside $[0.16, 0.22]\,\text{s}$ (e.g., \texttt{ood\_ep\_014}: $0.9249 - 0.55 - 0.15 - 0.02 = 0.2049\,\text{s}$; \texttt{ood\_ep\_038}: $0.9213 - 0.55 - 0.15 - 0.02 = 0.2013\,\text{s}$); \texttt{real\_human\_ood\_manifest.json} omits per-episode transient IDs, flank lengths, and final peak counts.
LibriSpeech male bystander buckets \texttt{blue\_M} and \texttt{green\_M} contained $4$ unique clips each (below the $6$-clip target).

\begin{table}[htbp]
  \centering
  \caption{\textbf{D1 modular clap-detector execution audit on the $9$ real double-clap episodes (retrospective exploratory, Suite~3A raw shard bundles).}}
  \label{tab:d1_clap}
  \footnotesize
  \setlength{\tabcolsep}{4pt}
  \begin{tabular}{@{}lrrrr@{}}
    \toprule
    Modular arm & Logged rows & Timed (\texttt{dt\_clap\_ms} $>0$) & Skipped (\texttt{PAUSED}) & Detected \\
    \midrule
    MOD-CAS & $36$ & $36$ & $0$ & $0/9$ \\
    MOD-SEP & $32$ & $32$ & $0$ & $0/9$ \\
    MOD-SEP-FB & $35$ & $33$ & $2$ & $0/9$ \\
    MOD-SEP-ORC & $44$ & $37$ & $7$ & $0/9$ \\
    \midrule
    Total (correlated) & $147$ & $138$ & $9$ & $0/9$ per arm \\
    \bottomrule
  \end{tabular}
\end{table}

\paragraph{Suite~3B Offline Acoustic Transfer.}
Table~\ref{tab:suite3b} reports key locked-point Suite~3B metrics (evaluated at commit \texttt{4b9fbdf} using calibration locked at \texttt{b582287}) across LibriSpeech \texttt{test-clean} ($40$ speakers---$20$ eligible female and $20$ eligible male---for standalone SV; deterministic indexing in \texttt{real\_human\_ood.py} selects $20$ distinct anchor speakers across $180$ positive + $180$ operator-absent mixtures, and Suite~3B verification is summary-level because \texttt{suite3b\_acoustic\_transfer/} persists \texttt{summary.json} without per-mixture JSONLs) and ESC-50, with the remaining registered operating-point metrics from \texttt{suite3b\_acoustic\_transfer/summary.json} reported here for completeness:
single-speaker ECAPA clean AUROC $0.9850$, EER $6.0\%$, TPR $184/200$ ($92.0\%$), $\text{FPR}_{\text{same}}=4.0\%$, $\text{FPR}_{\text{cross}}=3.0\%$, single-speaker overlap-gate FPR $23/400$ ($5.75\%$), and eligible single-speaker fallback FPR $2/184$ ($1.09\%$);
ambient ($15\text{--}25\,\text{dB}$) AUROC $0.9627$, EER $10.5\%$, TPR $162/200$ ($81.0\%$), $\text{FPR}_{\text{same}}=5.0\%$, $\text{FPR}_{\text{cross}}=3.0\%$, single-speaker overlap-gate FPR $28/400$ ($7.00\%$), and eligible single-speaker fallback FPR $8/178$ ($4.49\%$);
positive-mixture overlap-gate TPR $162/180$ ($90.00\%$) clean / $159/180$ ($88.33\%$) ambient, operator-stream selection accuracy $172/180$ ($95.56\%$) / $161/180$ ($89.44\%$), and separated SV TPR $169/180$ ($93.89\%$) / $159/180$ ($88.33\%$).
WER denotes aggregate edit distance divided by total reference words on the selected stream (which does not isolate separator quality alone), whereas word recall denotes mean utterance-level multiset word recall.
Unedited ESC-50 \texttt{clapping} ($n=40$) is heterogeneous (including continuous crowd applause), and unedited \texttt{door\_wood\_knock} ($n=40$) includes multi-knock clips; isolated ESC-50 controls ($n=2$ pairs, $n=5$ single claps, $n=5$ single knocks) reflect the executed extraction procedure (Appendix~\ref{app:repro}) rather than the planned $40/40/40$ target.

\begin{table}[htbp]
  \centering
  \caption{\textbf{Suite~3B key locked-point offline zero-sim real-human acoustic transfer (eval \texttt{4b9fbdf}, calibration \texttt{b582287}).} Reports unmixed reference alongside mixture and separated selected stream, with the Kokoro train channel/prefix SV reference separated below LibriSpeech mixtures; remaining registered operating-point metrics appear in the Appendix~\ref{app:real_audio} text and archived \texttt{summary.json}.}
  \label{tab:suite3b}
  \begingroup\small\setlength{\tabcolsep}{3pt}
\begin{tabular}{@{}lrrr@{}}
\toprule
Metric & Condition & Clean & Ambient \\
\midrule
WER & Unmixed & 7.97\% & 7.82\% \\
WER & Mixture & 60.67\% & 63.44\% \\
WER & Selected stream & 20.98\% & 28.17\% \\
Word recall & Unmixed & 93.58\% & 93.16\% \\
Word recall & Mixture & 53.19\% & 50.53\% \\
Word recall & Selected stream & 81.58\% & 74.11\% \\
SV false accepts & Mixtures & 80/180 & 87/180 \\
Fallback recovery & Mixtures & 0/5 & 0/5 \\
Fallback false accepts & Mixtures & 1/6 & 1/6 \\
\midrule
Kokoro train cal. & Reference condition & Train split & --- \\
\midrule
SV false accepts & Channel/prefix & 24/175 & --- \\
\midrule
ESC-50 & Detector & Raw & Normalized \\
\midrule
Clapping & Hits & 18/40 & 10/40 \\
Isolated pair & Hits & 0/2 & 0/2 \\
Single clap & False positives (isolated) & 0/5 & 0/5 \\
Single knock & False positives (isolated) & 0/5 & 0/5 \\
Coughing & False positives & 0/40 & 0/40 \\
Door wood knock & False positives & 0/40 & 0/40 \\
Footsteps & False positives & 0/40 & 0/40 \\
Laughing & False positives & 10/40 & 10/40 \\
\bottomrule
\end{tabular}
\endgroup

\end{table}

% ============================================================================
\section{Reproducibility, Compute Ledger, Deviations, and Invalidated Runs}
\label{app:repro}

\paragraph{Deterministic Regeneration, Availability, and Verification Scope.}
\emph{Availability statement:} Code, tracked governance verdicts, rollout frames, and verification scripts are released under the MIT License at \url{https://github.com/fanshengzhe97/midmotion}; full raw \texttt{runs/} evaluation archives ($\sim 158\,\text{MB}$) and qualitative \texttt{.mp4} demo videos are archived separately from the lightweight source checkout, while the $9$ invalidated directories are isolated via \texttt{INVALIDATED.json} markers.
All seven figures (\texttt{paper/\allowbreak figures/\allowbreak fig\{1..6\}\_*.pdf} and \texttt{fig\_app\_deadline\_curves.pdf}), five LaTeX table fragments (\texttt{paper/\allowbreak tables/\allowbreak table\{1..5\}\_*.tex}), and \texttt{paper/\allowbreak generated\_tables.json} are deterministically regenerated from unpacked raw \texttt{runs/} JSON/JSONL and shard-bundle archives together with the tracked rollout-frame manifest (\texttt{paper/\allowbreak assets/\allowbreak rollout\_frames/\allowbreak rollout\_manifest.json}) via \texttt{scripts/\allowbreak generate\_paper\_assets.py}, which enforces \texttt{INVALIDATED.json} rejection, shard calibration-SHA identity, rollout-crop SHA-256 verification, and Suite~3A anti-pooling guards.
On a fresh source checkout without raw \texttt{runs/}, \texttt{python3 scripts/\allowbreak verify\_release.py} checks tracked verdicts, \texttt{seed\_registry.json}, frozen JSON anchors, rollout-frame checksums, BibTeX/LaTeX integrity, zero \texttt{\textbackslash resizebox}, and inline Tables~\ref{tab:holm} and~\ref{tab:compute} (ledger arithmetic, M4B verdict, and optional demo manifest; it does not reconstruct historical M0--M3C \texttt{DONE.json} logs).
With the raw \texttt{runs/} archive unpacked, \texttt{python3 scripts/\allowbreak verify\_release.py {-}{-}require-raw} additionally recomputes Holm $m=3$ and $m=2$ statistics from raw JSONLs and compares regenerated JSON and \texttt{.tex} table fragments fully in memory (requiring no writable temporary directory, and hard-failing if raw inputs are missing).
Optional demo videos (\texttt{scripts/\allowbreak record\_demo\_videos.py}, with keyframes extracted via \texttt{scripts/\allowbreak extract\_paper\_frames.py}) are separate post-evaluation qualitative replays whose live-latency wall-clock timings can differ slightly from locked evaluation traces (disclosed per episode in Figure~\ref{fig:rollouts}).

\begin{table}[t]
  \centering
  \caption{\textbf{Complete transparent compute ledger across the MidMotion project} (all datacenter GPU runs on cloud datacenter GPUs; evaluation episodes were distributed across two cloud datacenter GPUs, with one GPU per shard, including all invalidated and exploratory runs; $0.00\,\text{CU}$ Colab spent in Milestones~4--5). Subtotals reflect sums of unrounded milestone figures ($23.8201 + 1.5510 + 1.1540 + 1.7520 = 28.2771 \to 28.28\,\text{h}$; $29.4920 + 28.2771 = 57.7691 \to 57.77\,\text{h}$). M5A Prep/Smoke ($0.36\,\text{h}$) comprises $0.204\,\text{h}$ logged in prep/smoke \texttt{DONE.json} files plus $0.156\,\text{h}$ node setup/transfer overhead; formal wave \texttt{DONE.json} records sum to $1.392\,\text{h}$. $^{\dagger}$Separate post-evaluation qualitative demo video rendering (\texttt{scripts/record\_demo\_videos.py}, zero evaluation or checkpoint changes) consumed an additional $0.069$ GPU-hrs ($0.046\,\text{h}$ / $165.3\,\text{s}$ final $4$-video render logged in \texttt{demo\_videos/demo\_manifest.json} plus $0.023\,\text{h}$ Phase-0 smoke), excluded from the locked M0--M5A experimental totals.}
  \label{tab:compute}
  \footnotesize
  \setlength{\tabcolsep}{4pt}
  \begin{tabular}{@{}lp{6.3cm}rr@{}}
    \toprule
    Phase / Node & Scope & GPU-hrs & Colab CU \\
    \midrule
    M0--M3C-1 (Node~A + Colab) & Harness calib., visual/AV curriculum, Gate-0/0b & $29.49$ & $9.15$ \\
    M3C-Fix (Node~B) & \texttt{DEV\_AV\_V4} SFT/GRPO (\texttt{249f60b}) + P0 gates (\texttt{e1c7c29}) & $23.82$ & $0.00$ \\
    M4A Stage~1 (Node~B) & R1 inv.\ ($0.82\,\text{h}$) + R2 clean \texttt{6ebab1d} ($0.73\,\text{h}$; $0$ train) & $1.55$ & $0.00$ \\
    M4B Dual Gate (Node~B) & Check~1 \texttt{b582287} ($0.21\,\text{h}$) + Check~2 R1 inv.\ ($0.45\,\text{h}$) + R2 \texttt{77578f4} ($0.49\,\text{h}$) & $1.15$ & $0.00$ \\
    M5A Final Eval (Node~B) & Prep/Smoke/setup ($0.36\,\text{h}$) + Blind \& Real OOD \texttt{4b9fbdf} ($1.39\,\text{h}$; $0$ train) & $1.75$ & $0.00$ \\
    \midrule
    \textbf{Subtotal (Node~B)} & All paper-table checkpoints, gates \& blind evals (M3C-Fix--M5A) & $\mathbf{28.28}$ & $0.00$ \\
    \textbf{Grand Total (M0--M5A)}$^{\dagger}$ & All exploration, invalidated runs \& formal evals & $\mathbf{57.77}$ & $\mathbf{9.15}$ \\
    \bottomrule
  \end{tabular}
\end{table}

\paragraph{Pre-Registration Deviation Ledger.}
Seven deviations between pre-registered briefs and executed runs are preserved unmodified:
(1)~\emph{Suite~3A GPU-1 canary drift warning:} \texttt{shard\_1} logged $6/15$ canary drift warnings ($+10.39\text{--}16.07\,\text{ms}$, including four consecutive blocks $11/13/15/17$; $7/30$ across both shards; Suite~1 separately logged $2/46$ warnings with no sustained drift) and merged without halting despite the brief's $>10\,\text{ms}$ halt clause. Canary probes measure \texttt{SFT-V2} only, executing every $18$ arm-episodes in Suite~1 and every $12$ arm-episodes (after complete $6$-arm blocks) in Suite~3A, plus a trailing probe. Merged \texttt{summary.json} preserves the two initial baselines ($120.803\,\text{ms}$ on GPU-1 vs.\ $130.496\,\text{ms}$ on GPU-0) and $7/30$ total warnings, while the exact per-block probe sequence ($6/15$ warnings, steady-state $127.11\text{--}136.88\,\text{ms}$ vs.\ GPU-0 $125.83\text{--}141.81\,\text{ms}$) is preserved in \texttt{suite3a\_sh\{0,1\}/summary.json} (\texttt{latency\_canary.records}) and per-shard \texttt{progress.jsonl} logs; merged Suite~3A calls record $0/3{,}607$ ticks $>350\,\text{ms}$ ($0/1{,}708$ on GPU-0 and $0/1{,}899$ on GPU-1). Across shards, pooled call-level median latency is lower on GPU-1 for $5/6$ arms (e.g., MOD-CAS $164.950 \to 155.784\,\text{ms}$), whereas the median of per-episode medians is lower on GPU-1 for only $2/6$ arms (MOD-SEP $184.39 \to 178.16\,\text{ms}$, MOD-SEP-FB $174.04 \to 171.65\,\text{ms}$; the other four arms are $+0.44$ to $+1.99\,\text{ms}$ higher). Descriptively, direction holds on both shards (MOD-SEP-FB vs.\ GRPO-V4 hybrid switches: $6/9$ vs.\ $2/9$ on GPU-0 and $8/9$ vs.\ $3/9$ on GPU-1; native cough false pauses on \texttt{ood\_ep\_047} GPU-0 and \texttt{ood\_ep\_029} GPU-1), though this cannot estimate an unobserved drift-free replay. Because small timing shifts can affect $20\,\text{ms}$ tick-application boundaries, this qualified disposition explicitly supersedes the archived Milestone~5A audit report's (\texttt{optionB\_final\_eval\_audit\_report.md}) earlier characterization of Suite~3A canary drift as benign cold-start with guaranteed zero bias; the historical audit artifact is preserved unmodified and the missed halt stands as a formal protocol deviation.
(2)~\emph{Suite~3A Subtest~1 mechanism-telemetry predicate:} \texttt{optionB\_final\_eval\_brief.json} specified fixed raw-threshold predicates (\texttt{sv\_score < tau\_sv} vs.\ \texttt{sv\_score >= tau\_sv} with \texttt{CONTINUE}), whereas \texttt{eval\_closed\_loop.py} evaluates any branch-specific \texttt{sv\_is\_operator} acceptance across ticks (using $\tau_{\text{sv\_sep}}=0.120234$ or $\tau_{\text{sv\_sep\_fallback}}=0.217901$ on separated paths) and requires all observed intent actions to be \texttt{CONTINUE} with no wrong lift; Section~\ref{sec:recorded} and Appendix~\ref{app:real_audio} report both the executed router counts ($16/18$ MOD-SEP, $14/18$ MOD-SEP-FB) and fixed-$\tau_{\text{sv}}$ sensitivity counts over logged scores ($17/18$ and $15/18$, $0$ \texttt{CONTINUE}).
(3)~\emph{ESC-50 transient extraction procedure:} the brief specified a $150\,\text{ms}$ attack-centered window with $\ge 200\,\text{ms}$ quiet on both flanks and an explicit final one-peak verification; \texttt{real\_human\_ood.py} instead starts the $150\,\text{ms}$ crop $25\,\text{ms}$ before burst onset, permits shortened boundary flanks at clip edges, relies on candidate suppression rather than a separate final one-peak check, caps selection at $2$ candidates per source file, and prepends a $0.02\,\text{s}$ onset pad in \texttt{compose\_real\_double\_clap\_waveform} (\texttt{real\_human\_ood\_manifest.json} omits per-episode transient IDs, flank lengths, and final peak counts). The resulting $5$-clap pool and $2/5/5$ isolated denominators reflect this executed procedure, and Suite~3A/3B outcomes are retained as descriptive results conditional on these stimuli.
(4)~\emph{Suite~3B reference population and isolated denominators:} Kokoro comparisons are descriptive train-relative comparisons (distinct scoring rule from the brief's DEV/BLIND clause, superseding the historical audit's categorical $>15\,\text{pp}$ failure wording), and isolated ESC-50 controls were $2/5/5$ rather than $40/40/40$ under the executed extraction procedure above.
(5)~\emph{2-GPU episode sharding placement:} Suite~1 ($54/54$) and Suite~3A ($27/27$) executed complete, balanced, duplicate-free shards validated by global IDs, though concrete placement differed from the brief's $k=i//6$ and $k=i//3$ parity shorthand.
(6)~\emph{Stage~1.5 Check~2 R1-to-R2 update:} after invalidating Check~2 R1, clean R2 (\texttt{77578f4}) fixed training at $450$ steps (batch $16$, $600$ clean controls, offline anchor ending $-0.15\,\text{s}$), split Probes~A and~B across GPU-0 and GPU-1 (vs.\ the R1 brief's $400$ steps / $300$ controls / $-0.05\,\text{s}$ / GPU-1), and sampled independent pre-onset noise across twins while enforcing bitwise post-onset identity (\texttt{np.array\_equal}) at construction time in \texttt{stage1\_5\_audio\_twin\_probe.py}.
(7)~\emph{Phase-0 non-blind smoke GPU-1 canary drift warning:} during the pre-blind Phase-0 smoke run on non-blind \texttt{DEV\_AV\_V5} ($N=12$, $0$ blind episodes touched), GPU-1 (\texttt{m5a\_smoke\_sh1/progress.jsonl}) logged three trailing latency canary drift warnings on probes~\#4--\#6 ($+11.985$, $+15.454$, and $+10.927\,\text{ms}$ vs.\ its $128.27\,\text{ms}$ baseline; \texttt{load\_1m} $20.49\text{--}25.46$), while GPU-0 logged $0/7$ warnings ($132.918\,\text{ms}$ baseline) and all six arms recorded $0$ ticks $>350\,\text{ms}$. No contemporaneous continuation sign-off record exists beyond the automated merge; retrospectively, the brief's sustained-block halt clause did not quantify a block threshold or explicitly enumerate Phase-0 smoke. In formal Suite~1, all $46$ canary probes recorded $0$ positive drift warnings ($0/23$ on GPU-0; $2/23$ negative/faster warnings of $-12.05$ and $-10.67\,\text{ms}$ on GPU-1) and $0$ ticks $>350\,\text{ms}$; while faster formal probes do not prove latency could never affect outcomes, no evidence indicates that Suite~1 blind outcomes were affected.

\paragraph{Nine Machine-Isolated Invalidated Runs.}
All nine invalidated runs are isolated via \texttt{INVALIDATED.json} and programmatically excluded from every asset:
\texttt{m2\_stage2c\_2d978e3} (M2 R1 false-negative fix);
six \texttt{m3\_6f22259\_lj\_w\{base,small\}\{,\_iso,\_quiet\}} runs (\texttt{ctranslate2==4.9.4} stalls $>500\,\text{ms}$);
\texttt{m4\_stage1\_c69225b} (Stage~1 R1 own-bugs in paused-speech \texttt{DoubleClap} and full-utterance $\tau_{\text{sv\_sep}}$);
and \texttt{m4b\_check2\_b582287} (Check~2 R1 modulo-collision shortcut).

\end{document}